\documentclass[dvipsnames,table]{article}
\pdfoutput=1
\usepackage[T1]{fontenc}
\usepackage{colm2024_conference}

\usepackage{amsmath}
\usepackage{booktabs}
\usepackage{multirow}
\usepackage{tabularx}
\usepackage{array}
\usepackage{graphicx}
\usepackage{float}
\usepackage{caption}
\usepackage{subcaption}
\usepackage{enumitem}
\usepackage{algorithm}
\usepackage{algpseudocode}
\usepackage{xurl}
\usepackage[skins]{tcolorbox}
\usepackage{newtxtext,newtxmath}

\let\cite\citep

\usepackage{amsmath,amsfonts,bm}

\def\eqref#1{equation~\ref{#1}}
\def\Eqref#1{Equation~\ref{#1}}

\def\1{\bm{1}}

\DeclareMathAlphabet{\mathsfit}{\encodingdefault}{\sfdefault}{m}{sl}
\SetMathAlphabet{\mathsfit}{bold}{\encodingdefault}{\sfdefault}{bx}{n}

\definecolor{Highlight}{rgb}{0.21,0.49,0.74}

\newcommand{\officerules}{\textsc{OfficeRL-Rules}}
\newcommand{\officemodel}{\textsc{OfficeRL}-9B}
\newcommand{\officedataset}{\textsc{OfficeRL}-500}

\definecolor{appWord}{HTML}{1960D2}
\definecolor{appExcel}{HTML}{198346}
\definecolor{appPPT}{HTML}{D2462B}
\newcommand{\appbadge}[2]{\tikz[baseline=0pt]{\fill[#1, rounded corners=1.3pt] (0,-0.9pt) rectangle (7.4pt,6.5pt); \node[inner sep=0, text=white, font=\fontsize{5.4}{5.4}\sffamily\bfseries\selectfont] at (3.7pt,2.8pt) {#2};}}
\newsavebox{\appWbox}
\newsavebox{\appXbox}
\newsavebox{\appPbox}
\AtBeginDocument{%
  \sbox{\appWbox}{\appbadge{appWord}{W}}%
  \sbox{\appXbox}{\appbadge{appExcel}{X}}%
  \sbox{\appPbox}{\appbadge{appPPT}{P}}%
}
\DeclareRobustCommand{\appW}{\usebox{\appWbox}}
\DeclareRobustCommand{\appX}{\usebox{\appXbox}}
\DeclareRobustCommand{\appP}{\usebox{\appPbox}}

\newtcolorbox{promptbox}[2][]{%
  enhanced,
  colback=wenxinbg, colframe=wenxinblue!85!black,
  colbacktitle=wenxinblue!85!black, coltitle=white,
  fonttitle=\sffamily\bfseries\small, title={#2},
  fontupper=\small,
  left=2mm, right=2mm, top=1mm, bottom=1.2mm,
  boxrule=0.6pt, arc=1.2mm,
  before skip=12pt plus 2pt, after skip=12pt plus 2pt,
  before upper={\raggedright\parindent=0pt \parskip=4.5pt plus 1pt},
  #1,
}

\runningtitle{OfficeRL}
\paperdate{\today}

\title{OfficeRL: Training Office-Editing Agents via Verified Task Synthesis}

\author{%
\centering
\small
\textbf{%
  Mingxuan Li$^{1,2}$ \hspace{3mm}
  Jingbo Zhou$^{2,*,\dagger}$ \hspace{3mm}
  Le Zhang$^{2}$ \hspace{3mm}
  Dejing Dou$^{1,3,*}$ \hspace{3mm}
  Hua Wu$^{2,*}$%
} \\[0.5em]
$^{1}$College of Computer Science and Artificial Intelligence, Fudan University \\
$^{2}$Large Model Frontier Research Department, Baidu Inc., China
\hspace{4mm} $^{3}$BEDI Cloud \\[0.4em]
$^{*}$Corresponding authors \hspace{4mm} $^{\dagger}$Project Lead \\[0.4em]
\texttt{limingxuan25@m.fudan.edu.cn} \hspace{0mm}
\texttt{\{zhoujingbo,zhangle09,wu\_hua\}@baidu.com} \hspace{0mm}
\texttt{dejingdou@gmail.com}%
}

\makeatletter
\def\@abstract{

Large language model (LLM) agents show promise for improving productivity in knowledge work, where editing documents, spreadsheets, and presentations is a routine activity. Prior work has focused largely on application-specific tasks such as generating slides and performing spreadsheet calculations. How to systematically train agents through reinforcement learning (RL) to make precise, user-specified edit actions across applications remains underexplored. A central challenge is to translate the intended effects of diverse Office operations into conditions that can be verified reliably in the saved file. We present \textsc{OfficeRL}, to our knowledge the first open RL environment for training Office-editing agents with verifiable rewards across Word, Excel, and PowerPoint. We unify editing tasks across the three applications by encoding the expected effects of Office operations as 675 executable rules over Office Open~XML (OOXML) files. Then we use a synthesis pipeline that combines rules to create multi-goal editing tasks for documents retrieved from Common Crawl or generated by LLMs. A deterministic scorer applies the relevant rules and whole-file integrity checks to each submitted document. We train Qwen3.5-9B on these tasks in \textsc{OfficeRL} using group-relative RL (DPPO-TV). The resulting model, \officemodel{}, outperforms its base model on four external professional benchmarks (SpreadsheetBench Verified, PPT-Eval, WordEval, and OmegaUse-OfficeVal) and surpasses the larger Qwen3.5-35B-A3B on each benchmark's primary metric. Relative to Qwen3.5-9B, it improves the success rate on PPT-Eval by 20.0 percentage points and the pass rate on SpreadsheetBench Verified by 18.8 points. We openly release all assets at \url{https://github.com/baidu-frontier-research/OfficeRL}.}
\makeatother

\begin{document}
\maketitle

\begin{figure}[H]
  \centering
  \includegraphics[width=0.9\textwidth]{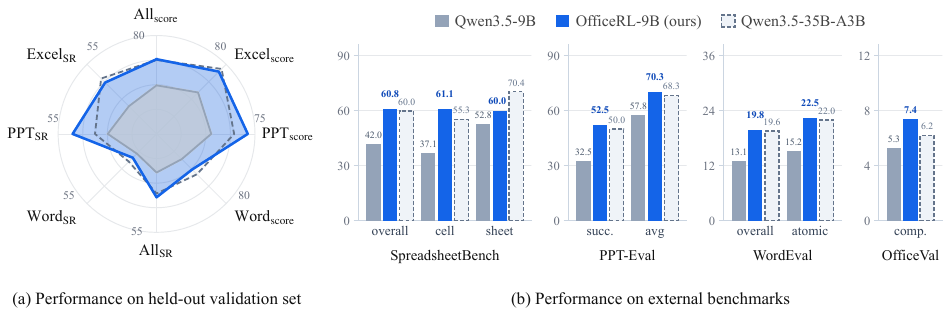}
  \caption{\officemodel{} vs.\ Qwen3.5-9B (baseline) and the larger open-weight Qwen3.5-35B-A3B under our unified sandbox protocol. (a)~Held-out validation rule score and strict success rate (SR), overall and per application (Table~\ref{tab:val}). (b)~External benchmarks from Table~\ref{tab:external}: SpreadsheetBench Verified, PPT-Eval, WordEval, and OmegaUse-OfficeVal.}
  \label{fig:teaser}
\end{figure}

\clearpage
\pagestyle{normalpage}

\section{Introduction}
\label{sec:intro}

Editing existing documents, spreadsheets, and presentations to meet detailed user requirements is a common part of knowledge work. Prior research on large language model (LLM) agents for Office productivity has largely focused on application-specific tasks such as slide generation \citep{zheng2025pptagent,ge2025autopresent} and spreadsheet computation \citep{li2023sheetcopilot,chen2024sheetagent}. However, these applications share a broader requirement that has received less attention: agents must be able to carry out a set of specified edits to an existing file. Typical requests include applying a 12\,pt font and 1.5 line spacing to a paragraph, merging header cells and recalculating totals, or linking a button to slide~7. Even when individual edits are straightforward, fulfilling the request can be challenging because the agent must identify the relevant elements and coordinate multiple changes so that the saved file satisfies the full specification. In a recent study \citep{lv2026officeeval}, which uses deterministic checks to grade 200 Office editing tasks, an evaluated frontier coding agent earned 69\% of the available rubric points, compared with a community-based human reference score of 95.5\%.

Reinforcement learning (RL) with verifiable rewards offers a promising way to close this gap \citep{guo2025deepseekr1,pan2024swegym}, but training these agents systematically across Office applications lacks a cross-application verifiable training environment. Scaling RL training requires an environment that can generate tasks with realistic input files and grade the resulting edits automatically. Existing Office benchmarks typically provide fixed evaluation sets with checks configured for the released tasks.

A critical challenge in building such a pipeline is to represent the intended outcome of each type of Office edit as a set of properties that can be reliably verified from the saved file. Our key insight is that the edit specification provides the basis for deterministic verification by identifying the target elements and specifying the properties they should have after editing. We encode these requirements as executable checks on the saved Office Open~XML (OOXML) package, so the verifier can grade the submitted file directly against the specification. This parallels test-based verification in software engineering, where unit tests check whether a repository change satisfies the specified behavior \citep{jimenez2024swebench,pan2024swegym,yang2025swesmith}. Before releasing a task, we apply the same verifier to both the initial document and a gold document to confirm that the requested edits are needed and satisfied the specification.

Building on this principle, we introduce \textsc{OfficeRL} and \officedataset{}. To our knowledge, they are the first open RL environment and the first open training dataset, respectively, to support RL with verifiable rewards for editing existing Word, Excel, and PowerPoint files. Figure~\ref{fig:overview} summarizes how the framework supports task synthesis and policy training. The framework supports two routes for obtaining an initial document (Figure~\ref{fig:overview}a). The real-document (\emph{real-doc}) route starts with a document retrieved from Common Crawl and samples rules applicable to the objects it contains. The synthetic-document (\emph{synth-doc}) route samples rules first and uses an LLM to generate a document that contains the corresponding targets, guided by a persona \citep{ge2024personahub} and a style reference. Using the \emph{synth-doc} route, we construct \officedataset{}, a collection of 525 verified tasks, each with one, two, four, or six editing goals.

In addition to the source inputs described above, \textsc{OfficeRL} comprises three main components, shown in Figure~\ref{fig:overview}b--d. The Rule Catalog provides a shared representation for editing goals across Word, Excel, and PowerPoint through 675 executable rules. These rules specify verifiable outcomes for formatting, document structure, computed values, cross-object references, and layout in OOXML files. The Verified Task Synthesis constructs editing tasks and their associated scoring configurations (Figure~\ref{fig:overview}c). At its core is \officerules{}, a deterministic scorer that evaluates the selected rules and performs whole-file integrity checks (\S\ref{sec:env}). The selected rules guide both task construction and verification. Using the source inputs, the Generator translates the selected rules into a natural-language instruction and edits a copy of the initial document to produce a gold document. For a task to be accepted, every selected rule must fail on the initial document and pass on the gold document, which must also pass the integrity checks. This establishes that each goal requires a change and that all goals can be satisfied together in a single valid file. A separate LLM Auditor reviews the instruction, documents, and rendered previews for issues that the executable checks may miss (\S\ref{sec:synthesis}). During RL on Verified Rewards (Figure~\ref{fig:overview}d), the policy receives the initial document and the instruction and submits an edited file. We train the policy with group-relative RL using DPPO-TV \citep{qi2026dppo}, taking the deterministic score of the submitted file as the primary reward with small per-turn penalties observed directly by the environment (\S\ref{sec:training}).

We train Qwen3.5-9B with RL on \officedataset{} to obtain \officemodel{}. The trained model outperforms its base model on the held-out validation set and all four external benchmarks (\S\ref{sec:evaluation}). Scores increase from 42.0\% to 60.8\% on SpreadsheetBench Verified, from 32.5\% to 52.5\% on PPT-Eval, from 13.1\% to 19.8\% on WordEval, and from 5.3\% to 7.4\% on OmegaUse-OfficeVal. \officemodel{} also surpasses the larger open-weight Qwen3.5-35B-A3B on the primary metric of each evaluation (Figure~\ref{fig:teaser} and Tables~\ref{tab:external}--\ref{tab:val}). Our behavioral analysis shows that RL induces an iterative \emph{edit--render--inspect} workflow across all four external benchmarks and reduces file integrity failures on held-out validation from 19.5\% to 1.0\%. The first epoch delivers nearly 80\% of the validation score gain, and repeated inspection and repair in the second epoch raise the validation turn-cap hit rate from 1.0\% to 27.1\%. This late-stage \emph{turn bloat} helps explain the smaller gains on WordEval and OmegaUse-OfficeVal, with limited write API support posing an additional bottleneck for complex Word edits. Our contributions are threefold:

\begin{itemize}[leftmargin=1.2em,itemsep=1pt,topsep=2pt] 
  \item \textbf{A unified verifiable environment for Office editing.} We formulate Word, Excel, and PowerPoint editing as one verifiable task class backed by \officerules{}, a file-only deterministic OOXML scorer with 675 rules and five whole-file integrity checks inside an isolated sandbox (\S\ref{sec:taskdef}--\ref{sec:catalog}).
  
  \item \textbf{A verified task-synthesis pipeline and dataset.} We build a dual-route pipeline (\emph{real-doc} and \emph{synth-doc}) that uses the same scorer, LibreOffice save-invariance checks, and independent audits to certify every task before release, producing \officedataset{} (\S\ref{sec:synthesis}--\ref{sec:dataset}).
  
  \item \textbf{Synthetic-to-real RL transfer and behavioral analysis.} Training \officemodel{} solely on synthetic tasks yields consistent gains across four independent external benchmarks that widen with task complexity. Training also eliminates 95\% of integrity failures, induces a transferable \emph{edit--render--inspect} workflow, and pinpoints late-stage turn bloat and write APIs as key remaining bottlenecks (\S\ref{sec:training}--\ref{sec:evaluation}).
\end{itemize}

\section{Related Work}
\label{sec:related}

\subsection{Language Models for Office Tasks}

Office-editing agents either manipulate files through document libraries \citep{li2023sheetcopilot,chen2024sheetagent} or act as computer-use agents in a desktop GUI \citep{xie2024osworld,bonatti2024waa}.
The strongest results on these benchmarks still come from prompted frontier models.
Evaluation relies on general desktop and web suites, including WorkArena, BrowserGym, OSWorld, and Windows Agent Arena \citep{drouin2024workarena,lesellier2024browsergym,xie2024osworld,bonatti2024waa}, alongside Office-specific test sets.
These include SheetCopilot and SpreadsheetBench for spreadsheets \citep{li2023sheetcopilot,ma2024spreadsheetbench,zhu2026spreadsheetbench2}, PPTC for presentations \citep{guo2023pptc}, OfficeBench for cross-application workflows \citep{wang2024officebench}, and OmegaUse-OfficeVal for long-horizon Office workflows with executable verifiers \citep{zhou2026officeval}.
More recent benchmarks converge on deterministic, file-level grading.
WordEval \citep{park2026wordeval}, DocOps \citep{jiang2026docops}, and DeckEdit-Bench \citep{kim2026editppt} check directly whether the requested edits appear in the saved document while preserving unrelated content.
For open-ended design tasks, grading instead relies on judged rubrics \citep{gandhi2026ppteval}.
Closest to our scorer is OfficeEval \citep{lv2026officeeval}, which applies deterministic OOXML checks to the saved file, though neither the benchmark tasks nor the scoring code has been publicly released.
All of these are fixed test sets whose tasks are authored once; they cannot verify new tasks at the scale needed for RL.

\begin{table}[t]
\caption{Comparison of representative Office-editing benchmarks and RL training environments.}
\label{tab:sources}
\vspace{3pt}
\centering
\fontsize{8}{9.4}\selectfont
\newcommand{\tblsub}{\scriptsize}
\setlength{\tabcolsep}{4.5pt}
\renewcommand{\arraystretch}{1.22}
\renewcommand\tabularxcolumn[1]{m{#1}}
\begin{tabularx}{\textwidth}{%
  >{\linespread{0.95}\selectfont\raggedright\arraybackslash}m{1.03in}
  >{\centering\arraybackslash}m{0.42in}
  >{\hsize=1.14\hsize\linespread{0.95}\selectfont\raggedright\arraybackslash}X
  >{\hsize=0.86\hsize\linespread{0.95}\selectfont\raggedright\arraybackslash}X
  >{\linespread{0.95}\selectfont\raggedright\arraybackslash}m{0.74in}}
\toprule
Source & Apps & Task construction & Verifier & Scale \\
\midrule
\multicolumn{5}{l}{\emph{Fixed evaluation benchmarks}} \\
\rowcolor{black!4}
OfficeBench\newline{\tblsub\citep{wang2024officebench}} & \appW\ \appX & Curated cross-app workflows over authored files & Rule-based and fuzzy checks & Fixed (300) \\
OfficeEval\newline{\tblsub\citep{lv2026officeeval}} & \appW\ \appX\ \appP & Curated proficiency-exam tasks over authored files & Deterministic OOXML file checks & Fixed (200) \\
\rowcolor{black!4}
OmegaUse-OfficeVal$^\star$\newline{\tblsub\citep{zhou2026officeval}} & \appW\ \appX\ \appP & Curated long-horizon Office-suite workflow tasks & Per-task executable scripts & Fixed (100) \\
DocOps\newline{\tblsub\citep{jiang2026docops}} & \appW\ \appX\ \appP & Curated complex document-operation tasks & Per-task edit \& preservation scripts & Fixed (210) \\
\rowcolor{black!4}
SpreadsheetBench Verif.$^\star$\newline{\tblsub\citep{ma2024spreadsheetbench}} & \appX & Real-world cell- and sheet-level workbook tasks & Comparison against golden workbooks & Fixed (400) \\
WordEval$^\star$\newline{\tblsub\citep{park2026wordeval}} & \appW & Curated Word-native edits (atomic \& compositional) & Desktop Word COM edit \& preservation checks & Fixed (642) \\
\rowcolor{black!4}
PPT-Eval$^\star$\newline{\tblsub\citep{gandhi2026ppteval}} & \appP & Curated slide-editing tasks over authored decks & Rubric-based VLM judge & Fixed (120) \\
DeckEdit-Bench\newline{\tblsub\citep{kim2026editppt}} & \appP & Slide-editing tasks over real presentation decks & Edit/preservation rules + VLM judge & Fixed (183) \\
\midrule
\multicolumn{5}{l}{\emph{Scalable training environments}} \\
\rowcolor{black!4}
Spreadsheet-RL\newline{\tblsub\citep{chi2026spreadsheetrl}} & \appX & Pair forum-derived input \& oracle workbooks with rule filters & Comparison against oracle workbook & Scalable \\
pptxgym\newline{\tblsub\citep{pptxgym}} & \appP & Apply controlled damage to real decks under mechanical gates & Per-task verification scripts & Scalable \\
\midrule
\addlinespace[2pt]
{\textbf{O{\fontsize{6}{6}\selectfont FFICE}RL}}\newline{\tblsub(ours)} & \appW\ \appX\ \appP & \textbf{675-rule catalog on real/synth.\ docs; certify initial fail \& gold pass} & \textbf{File-only deterministic OOXML rules + integrity checks} & \textbf{Scalable (multi-app)} \\
\addlinespace[2pt]
\bottomrule
\end{tabularx}
\vspace{3pt}
\begin{minipage}{\textwidth}
\scriptsize\raggedright
\emph{Apps}: \appW~Word, \appX~Excel, \appP~PowerPoint (OfficeBench, OmegaUse-OfficeVal, and DocOps also include PDF or auxiliary apps).
\emph{Scale}: \emph{Fixed ($N$)} denotes a static set of $N$ authored tasks; \emph{Scalable} denotes procedural task synthesis with automated verification.
$^\star$External evaluation benchmarks used in \S\ref{sec:evaluation}.
\end{minipage}
\end{table}

\subsection{Training Office Agents}

Software engineering was the first domain to make repository-level editing trainable.
SWE-bench defines each task as an edit to a real repository verified by its unit tests \citep{jimenez2024swebench}, and SWE-Gym turns such tasks into an open training environment \citep{pan2024swegym}.
SWE-RL takes a lighter approach, pairing merged pull requests with their issues and rewarding textual similarity to the oracle patch rather than test execution \citep{wei2025swerl}.
In the terminal domain, Terminal-Bench provides challenging evaluations while Endless Terminals scales up synthetic training environments \citep{merrill2026terminalbench,gandhi2026endless}.
Within the Office domain, training environments remain split across single applications.
Spreadsheet-RL filters forum-derived input and oracle workbooks and rewards Excel agents by comparing against the oracle file \citep{chi2026spreadsheetrl}.
For presentations, pptxgym injects controlled damage into real decks under automated checks \citep{pptxgym}, while other work optimizes slide generation with rubric-based verifiable metrics \citep{xie2026present}.
Because each environment targets only one application, Word, Excel, and PowerPoint still share no rule catalog, scorer, or verification gate.
\textsc{OfficeRL} is, to our knowledge, the first open environment to unify all three applications under a single file-only OOXML rule catalog that supports scalable, verified task synthesis (Table~\ref{tab:sources}).

Once a reliable verifier is in place, RL with verifiable outcome rewards can scale agent training without a learned reward model \citep{guo2025deepseekr1,wei2025swerl}.
Group-relative policy optimization has become the standard recipe for this setting.
GRPO centers each rollout's advantage on the group mean \citep{shao2024deepseekmath}.
Subsequent variants drop standard-deviation normalization \citep{liu2025drgrpo}, filter zero-variance groups \citep{yu2025dapo}, augment advantages with a margin \citep{xiong-etal-2026-aapo}, compute sequence-level importance ratios \citep{zheng2025gspo}, or replace ratio clipping with a divergence trust region \citep{qi2026dppo}.
Because our rule score already provides a graded terminal signal, we train directly on outcome rewards without a learned critic or process reward model.
Specifically, we combine unnormalized advantages, zero-variance group filtering, and DPPO's total-variation trust region (\S\ref{sec:recipe}).

\section{The \textsc{OfficeRL} Environment and Dataset}
\label{sec:env}

\begin{figure}[t]
  \centering
  \includegraphics[width=\textwidth]{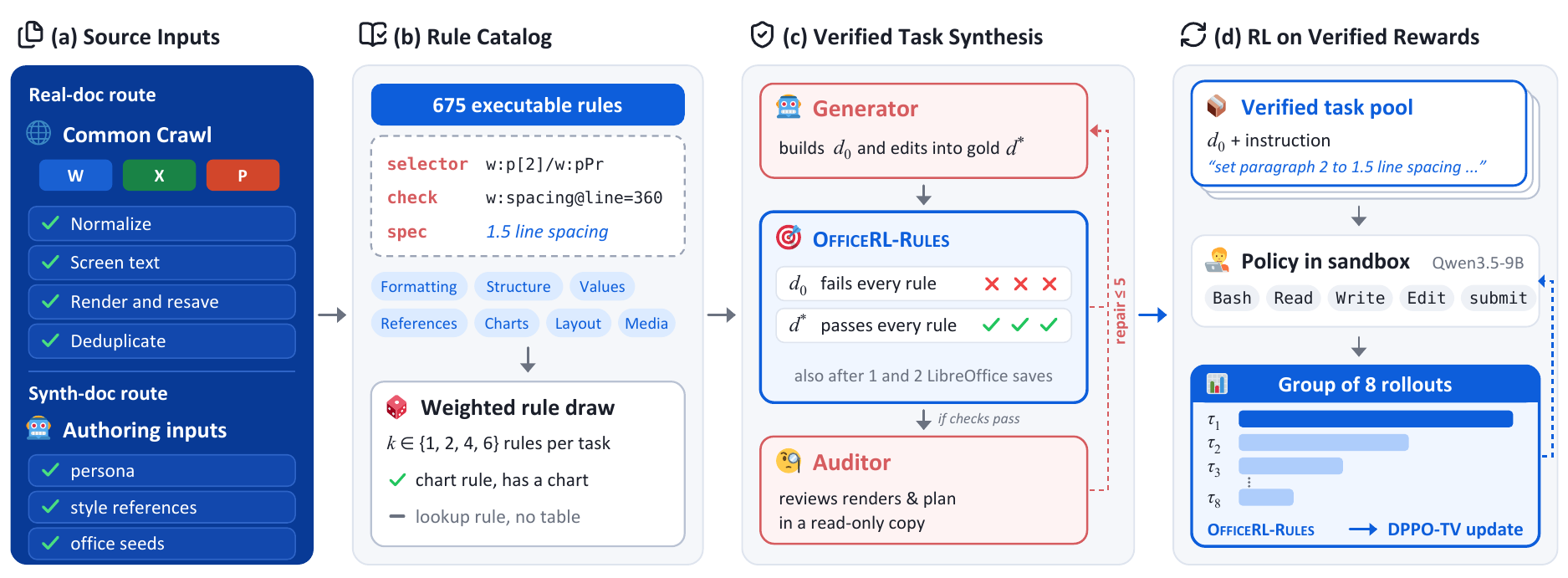}
  \caption{Overview of \textsc{OfficeRL}.}
  \label{fig:overview}
\end{figure}

\textsc{OfficeRL} is an environment for training and evaluating agents that edit Office documents (Figure~\ref{fig:overview}).
In each task, the agent receives a Word, Excel, or PowerPoint document and an instruction describing the requested edits.
The agent edits the file in a sandbox and submits it, and our deterministic scorer \officerules{} grades the saved OOXML package directly.

\subsection{Tasks and Scoring}
\label{sec:taskdef}

We study edit specifications over an existing document.
Each specification pairs edit targets, such as a paragraph, cell range, or slide object, with required properties like a font size, merged range, formula result, or hyperlink target.

A task consists of an application, an initial document $d_0$, a natural-language instruction, and $k$ goals.
Each goal $j\in\{1,\dots,k\}$ wraps a single executable rule returning a binary verdict $g_j(d)\in\{0,1\}$ on a candidate document $d$ (\officerules{} also supports weighted goals and conjunctive or disjunctive rule combinations).
Every candidate document also goes through five whole-file integrity checks relative to $d_0$ (Appendix~\ref{app:scorer}).
It must preserve the original document's content, contain only parseable XML parts, and avoid duplicated or redirected main parts.
It must also omit fake markup that merely mimics a requested effect (anti-imitation), and recalculate cleanly in LibreOffice whenever a rule reads computed values.
\officerules{} then assigns the gated score $S(d)\in[0,1]$:
\begin{equation}
S(d) = \begin{cases}
  \displaystyle \frac{1}{k}\sum_{j=1}^{k} g_j(d), & \text{if } d \text{ passes all five integrity checks}, \\[8pt]
  0, & \text{otherwise.}
\end{cases}
\label{eq:score}
\end{equation}
Zeroing the score upon any integrity failure blocks shortcuts such as rebuilding the file from scratch or adding undisplayed markup.
For an agent's submitted document $d_T$ after $T$ turns, we report the mean rule score $S(d_T)$ (scaled to 100) and \emph{strict success rate} (SR), the fraction of episodes with $S(d_T)=1$ (all goals and integrity checks pass).

\subsection{Rule Catalog and Sandbox}
\label{sec:catalog}

\begin{figure}[t]
  \centering
  \includegraphics[width=\textwidth]{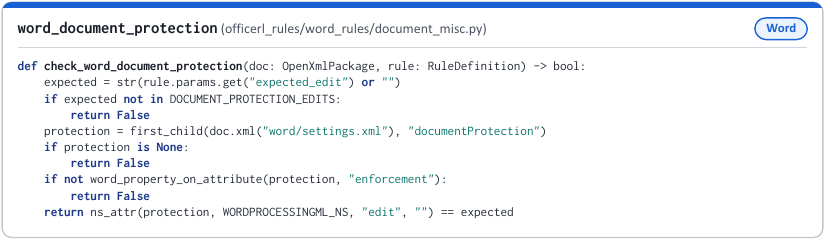}
  \caption{Example executable rule \texttt{word\_document\_protection} in \officerules{}. It verifies that protection is enforced rather than merely declared. Additional Excel and PowerPoint executable rules appear in Appendix~\ref{app:rule_examples}.}
  \label{fig:rule_example}
\end{figure}

All goals draw from a catalog of 675 \emph{rules}, one per check in the scorer's registry and pinned to its version.
Each rule is an executable check pairing an OOXML selector, a typed check, and a natural-language specification used by the Generator.
Figure~\ref{fig:rule_example} shows one executable rule verbatim (\texttt{word\_document\_protection}), and Appendix~\ref{app:rule_examples} gives two further examples for Excel and PowerPoint.
Table~\ref{tab:families} (Appendix~\ref{app:pipeline}) organizes the 101 eligible rule groups into families by what they require of the document.
These cover computed workbook answers, document structure, charts, pictures, slide order, and animations alongside character and paragraph formatting.

The agent works inside a network-isolated Docker sandbox with Python, standard OOXML libraries, and LibreOffice.
Following ReAct \citep{yao2023react}, we provide a persistent Bash shell along with \texttt{Read}, \texttt{Write}, \texttt{Edit}, and \texttt{submit} tools under fixed turn and token budgets (Appendix~\ref{app:hyper}).
The system prompt (Appendix~\ref{app:prompts}) directs the agent to edit the file in place via these libraries and verify its work by reopening the saved file or rendering it through LibreOffice.

\subsection{Verified Task Synthesis}
\label{sec:synthesis}

We synthesize training tasks using the pipeline shown in Figure~\ref{fig:overview}a--c.
The pipeline starts from either model-generated documents (\emph{synth-doc})
or documents retrieved from Common Crawl (\emph{real-doc}).
Both routes use the same deterministic planning, build--repair, and verification stages
(Appendix~\ref{app:stages}).

\paragraph{Source inputs.}
On the \emph{synth-doc} route, which produces \officedataset{}, we sample $k$ rules by catalog weight.
We pass three inputs to the Generator: a persona \citep{ge2024personahub}, page screenshots of a crawled template as a style reference, and pre-made \emph{Office seeds} for native objects such as SmartArt and PivotTables that Python libraries cannot create from scratch.
The Generator then authors an initial document $d_0$ containing the objects those rules require.
On the \emph{real-doc} route, we retrieve candidate OOXML files from Common Crawl and normalize them into plain documents by converting templates and macro-enabled packages and stripping author metadata.
We then run content and language screening followed by qualification checks (Appendix~\ref{app:stages}).
In this study, we train solely on \officedataset{} to test synthetic-to-real transfer, leaving \emph{real-doc} RL comparisons to future work (\S\ref{sec:limitations}).

\paragraph{Task generation.}
Before the first turn, we draw and fix the task's $k$ rules by catalog weight and never resample them.
An LLM \emph{Generator} sees only the parameter schemas and semantics of these selected rules rather than the full catalog.
It plans one goal per rule and binds each goal to concrete rule parameters.
We then run two symmetric build--repair loops.
The first produces and validates the \emph{initial document} $d_0$ (authored from scratch or checked against the supplied real document), and the second edits a copy of $d_0$ into a \emph{gold document} $d^\star$ that satisfies every goal.
On each attempt, deterministic code checks OOXML package integrity, renders the file via LibreOffice, and verifies the expected rule outcomes (every rule failing on $d_0$, or passing on $d^\star$).
Only after these checks pass does a separate LLM \emph{Auditor} review a read-only copy of the plan, rendered pages, and file.
Any blocking issue from code checks or the Auditor is returned to the Generator as a repair packet, with at most five repair attempts per stage before dropping the candidate.
The pipeline works with any LLM.
In our experiments, we use a proprietary LLM for both the Generator and the Auditor, running it through
the Codex harness \citep{bonamy2026codexharness}.
Prompts are shown in Appendix~\ref{app:prompts}.

\paragraph{Verification.}
We keep a candidate task only if \officerules{} confirms three conditions across both documents.
First, every rule must fail on $d_0$ while its target object exists in the file.
Second, every rule must pass on $d^\star$ with $S(d^\star)=1$.
Third, every goal must resolve to an executable rule without error.
Because the policy may edit or save files through LibreOffice at test time, we repeat these checks after one and two LibreOffice saves of each document.
This filters out tasks that a bare LibreOffice resave would accidentally solve on $d_0$, as well as edits on $d^\star$ that LibreOffice drops on reload.
Together, these checks ensure every kept task is solvable and faithfully scored.
Appendix~\ref{app:fidelity} audits instruction--rule fidelity across 48 stratified tasks.

\subsection{Dataset Statistics}
\label{sec:dataset}

\begin{figure}[t]
  \centering
  \includegraphics[width=\textwidth]{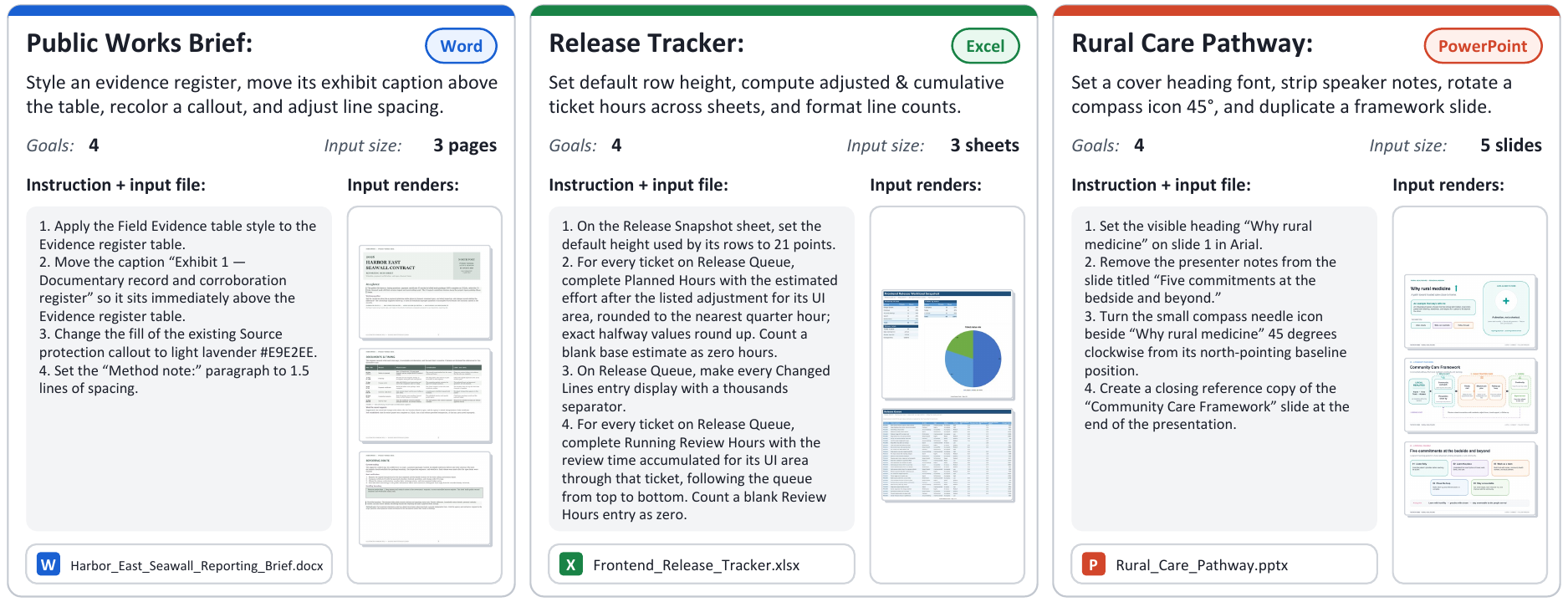}
  \caption{Three four-goal tasks from \officedataset{}.  Each card shows the instruction the policy receives, the input file name, and LibreOffice renders of the synthetic initial document $d_0$.  The headline summarizes the task for the reader and is not part of the prompt.}
  \label{fig:task_examples}
\end{figure}

We set per-application quotas of 75, 50, 25, and 25 tasks at goal counts $k=1,2,4,6$.
We include a large share of multi-goal tasks because single-goal rollout groups much more often have zero score variance and are filtered out during RL (Appendix~\ref{app:kanalysis}).
\officedataset{} fills these quotas by sampling uniformly from the kept tasks of one \emph{synth-doc} run, yielding 525 tasks and 1,275 goals across 493 distinct rules (Table~\ref{tab:realized}, Appendix~\ref{app:pipeline}).
Every task is in English, and Figure~\ref{fig:task_examples} shows one four-goal example per application.

\section{Training}
\label{sec:training}

We train our policy on \officedataset{} with group-relative RL using the DPPO-TV loss \citep{qi2026dppo}, and track its training dynamics across two epochs.

\subsection{Recipe}
\label{sec:recipe}

\paragraph{Reward.}
\label{sec:reward}

For a $T$-turn rollout $\tau$ that produces the final document $d_T$, we compute the reward by subtracting a capped penalty for issues flagged during the rollout from the gated rule score $S(d_T)$ defined in \Eqref{eq:score}:
\begin{equation}
R(\tau) = S(d_T) - \min\bigl(p\,N_{\mathrm{issue}}(\tau),\; p_{\max}\bigr).
\label{eq:reward}
\end{equation}
Here $N_{\mathrm{issue}}(\tau)$ counts environment-flagged issue occurrences across the turns of $\tau$ (rejected tool calls or command timeouts, counting each issue type at most once per turn).
Each occurrence is charged $p=0.02$ up to $p_{\max}=0.5$ per rollout, acting mainly as a tiebreaker among equal-scoring rollouts.
Rollouts hitting the 150-turn cap are graded on $d_T$ as it stands without extra discount.

\paragraph{Advantage and policy loss.}
\label{sec:loss}
For each task, we sample $n=8$ rollouts $\{\tau_i\}_{i=1}^{n}$ with trainable token sets $\mathcal{T}_i$ of size $L_i=|\mathcal{T}_i|$.
Every token $u\in\mathcal{T}_i$ receives the unnormalized, token-length-weighted advantage \citep{liu2025drgrpo}:
\begin{equation}
A_i = R(\tau_i) - \sum_{j=1}^{n}\alpha_j R(\tau_j), \qquad \alpha_j = \frac{L_j}{\sum_{m=1}^{n} L_m},
\label{eq:advantage}
\end{equation}
which enforces $\sum_{i=1}^{n} L_i A_i = 0$ so longer rollouts cannot tilt the update under the token-sum loss below.
We discard and refill groups with zero variance in $S(d_T)$ rather than $R$ \citep{yu2025dapo}, so updates are not driven solely by the auxiliary penalty.

Over each mini-batch $\mathcal{B}$ of rollouts, we minimize DPPO's binary total-variation loss (DPPO-TV) \citep{qi2026dppo} with fixed-constant scaling $L_{\max}$ (maximum response length) and no KL or entropy term:
\begin{equation}
\mathcal{L}(\theta)
= -\frac{1}{|\mathcal{B}|\,L_{\max}} \sum_{i\in\mathcal{B}} \sum_{u\in\mathcal{T}_i}
  M_{i,u}\,r_{i,u}(\theta)\,A_i,
  \quad
  r_{i,u}(\theta) = \frac{\pi_\theta(y_{i,u}\mid h_{i,u})}{\pi_{\mathrm{old}}(y_{i,u}\mid h_{i,u})}.
\label{eq:dppo}
\end{equation}
Here $y_{i,u}$ is a trainable token in rollout $i$ with preceding context $h_{i,u}$ and group advantage $A_i$ (\Eqref{eq:advantage}), and $\pi_\theta$ and $\pi_{\mathrm{old}}$ are the current and update-start policies.
The binary-TV mask $M_{i,u}\in\{0,1\}$ zeroes a token's gradient once its probability shifts past $\delta=0.15$ from $\pi_{\mathrm{old}}$ in the direction of $A_i$.
In practice, we also apply a safety ratio cap and token-level importance correction for asynchronous rollouts (up to three policy versions stale; full implementation objective in Appendix~\ref{app:hyper}).

\subsection{Training Setup}
\label{sec:train-setup}

We train Qwen3.5-9B \citep{qwen2026qwen35} on \officedataset{} (\S\ref{sec:dataset}) for 32 steps using \S\ref{sec:recipe}.
Each step keeps 32 non-degenerate groups of 8 rollouts (1,024 kept groups, $\approx$2 epochs after evicting zero-variance groups; Appendix~\ref{app:kanalysis}).
Rollouts run under the sandbox, tools, system prompt, and 150-turn budget of \S\ref{sec:catalog}, sampling at temperature 1.0 and top-$p$ 1.0.
Training runs with verl \citep{sheng2024hybridflow}, Megatron-LM \citep{shoeybi2019megatron}, and vLLM \citep{kwon2023vllm} (Appendix~\ref{app:hyper}).

\subsection{Training Dynamics}
\label{sec:dynamics}

\begin{figure}[t]
  \centering
  \includegraphics[width=\textwidth]{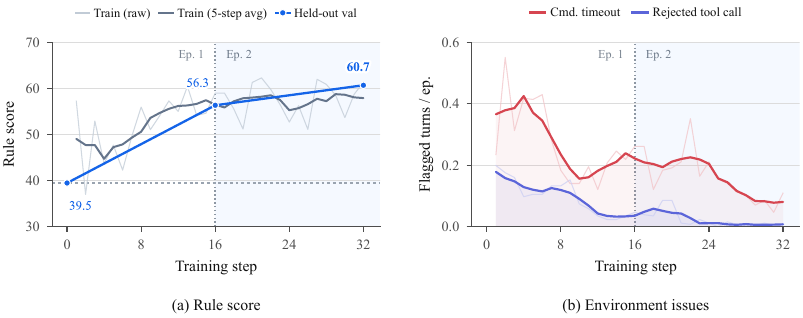}
  \caption{Training dynamics of \officemodel{} across 32 DPPO-TV steps.  (a)~Per-step training rollout rule score (faint raw, heavy 5-step moving average) and held-out validation score (Table~\ref{tab:val}).  (b)~Mean flagged turns per training episode for rejected tool calls and timed-out Bash commands.}
  \label{fig:dynamics}
\end{figure}

Figure~\ref{fig:dynamics} plots step-by-step training rollout metrics alongside checkpoints on our 96-task held-out validation set (\S\ref{sec:eval-setup}; checkpoint breakdown in Table~\ref{tab:behaviour}a).
Training and validation rule scores climb sharply during Epoch~1 and continue rising more gradually through Epoch~2 (Figure~\ref{fig:dynamics}a).
Meanwhile, environment-flagged tool errors fall steadily across both epochs (Figure~\ref{fig:dynamics}b): rejected tool calls drop $25\times$ (0.20 to 0.008 turns/episode) and timed-out Bash commands drop by more than half (0.23 to 0.11).
Episode-length trajectories and zero-variance group evictions are reported in Appendix~\ref{app:kanalysis}.

\section{Evaluation}
\label{sec:evaluation}

We evaluate \officemodel{} on a held-out validation set and four external benchmarks alongside the Qwen3.5-9B baseline and the larger open-weight Qwen3.5-35B-A3B \citep{qwen2026qwen35_35b}, then analyze how RL shifts agent behavior and where bottlenecks remain.

\subsection{Evaluation Setup}
\label{sec:eval-setup}

\paragraph{Evaluation sets.}
\label{sec:evalsets}
We evaluate on a held-out validation set of 96 disjoint tasks, with eight tasks per application and goal count ($k\in\{1,2,4,6\}$), synthesized under the same verified pipeline as \officedataset{}.
To measure transfer beyond our synthetic tasks and rule scorer, we also evaluate on four external benchmarks (marked $^\star$ in Table~\ref{tab:sources}).
Three are single-application suites: SpreadsheetBench Verified \citep{ma2024spreadsheetbench} (400 real spreadsheet tasks scored against golden workbooks), PPT-Eval \citep{gandhi2026ppteval} (120 slide-editing tasks graded by a rubric-based VLM judge),
WordEval \citep{park2026wordeval} (642 Word-editing tasks graded through desktop Microsoft Word), and
OmegaUse-OfficeVal \citep{zhou2026officeval} (100 long-horizon cross-application Office workflow tasks graded by per-task executable verifiers).
Normalized 8-gram checks confirm zero instruction overlap across all 1,262 external tasks.

\paragraph{Protocol.}
All evaluations reuse our training agent, sandbox image, tools, system prompt, and 150-turn budget (200 turns on OmegaUse-OfficeVal; Appendix~\ref{app:external}), sampling at temperature 1.0 and top-$p$ 1.0.
Each external benchmark is graded with its official evaluator (Appendix~\ref{app:external}).
On the validation set and the external benchmarks, we evaluate trained checkpoints (steps 0, 16 and 32), Qwen3.5-9B baseline and Qwen3.5-35B-A3B with one rollout per task (Appendix~\ref{app:hyper}).

\subsection{Main Results}
\label{sec:main}

\begin{table}[t]
\caption{External benchmark results under our unified sandbox and agent protocol.
We report Verified pass rates overall and on the cell-level (275) and sheet-level (125) subsets for SpreadsheetBench; success rate (\emph{succ.}) and mean rubric score (\emph{avg}) for PPT-Eval; case pass rates overall and on the atomic (546) and compositional (96) tracks for WordEval; and mean rubric completion (\emph{comp.}) and dimension-1 format/availability gate pass rate (\emph{dim1}) across all 100 OmegaUse-OfficeVal tasks.
Best results in each column are in bold.
For rough context under each benchmark's own harness (not controlled comparisons): product systems reach $\approx$70\% on the full 912-task SpreadsheetBench \citep{ma2024spreadsheetbench}, Claude Opus~4.5 reaches 45\%/62\% (GUI / API+skills) on PPT-Eval \citep{gandhi2026ppteval}, and Claude Code with Claude Opus~5 reaches 87.1\% on WordEval \citep{park2026wordeval}.}
\label{tab:external}
\centering
\footnotesize
\setlength{\tabcolsep}{3.2pt}
\begin{tabular}{l*{8}{c}>{\kern8pt}cc<{\kern8pt}}
\toprule
& \multicolumn{3}{c}{\textbf{SpreadsheetBench (400)}} & \multicolumn{2}{c}{\textbf{PPT-Eval (120)}} & \multicolumn{3}{c}{\textbf{WordEval (642)}} & \multicolumn{2}{c}{\textbf{OmegaUse-OfficeVal (100)}} \\
\cmidrule(lr){2-4}\cmidrule(lr){5-6}\cmidrule(lr){7-9}\cmidrule(lr){10-11}
\textbf{System} & overall & cell & sheet & succ. & avg & overall & atomic & comp. & comp. & dim1 \\
\midrule
Qwen3.5-35B-A3B & 60.0 & 55.3 & \textbf{70.4} & 50.0 & 68.3 & 19.6 & 22.0 & \textbf{6.2} & 6.2 & \textbf{87.0} \\
\midrule
Qwen3.5-9B (baseline) & 42.0 & 37.1 & 52.8 & 32.5 & 57.8 & 13.1 & 15.2 & 1.0 & 5.3 & 78.0 \\
\rowcolor{black!5}
\officemodel{} (ours) & \textbf{60.8} & \textbf{61.1} & 60.0 & \textbf{52.5} & \textbf{70.3} & \textbf{19.8} & \textbf{22.5} & 4.2 & \textbf{7.4} & 80.0 \\
$\Delta$ (ours $-$ base) & \textbf{+18.8} & +24.0 & +7.2 & \textbf{+20.0} & +12.5 & \textbf{+6.7} & +7.3 & +3.1 & \textbf{+2.0} & +2.0 \\
\bottomrule
\end{tabular}
\end{table}

\begin{table}[t]
\caption{Held-out validation results over the 96 disjoint tasks, split by application (top, 32 tasks each) and by goal count $k$ for the controlled 9B RL comparison (bottom, 24 tasks each).  \emph{Score} is the mean rule score and \emph{SR} is strict success rate (all goals passed), both scaled to 100.  Best results in each column are in bold.}
\label{tab:val}
\centering
\small
\begin{tabular}{lcccccccc}
\toprule
& \multicolumn{2}{c}{\textbf{All (96)}} & \multicolumn{2}{c}{\textbf{Excel (32)}} & \multicolumn{2}{c}{\textbf{Word (32)}} & \multicolumn{2}{c}{\textbf{PowerPoint (32)}} \\
\cmidrule(lr){2-3}\cmidrule(lr){4-5}\cmidrule(lr){6-7}\cmidrule(lr){8-9}
\textbf{System} & Score & SR & Score & SR & Score & SR & Score & SR \\
\midrule
Qwen3.5-35B-A3B & 60.1 & 33.3 & \textbf{74.7} & \textbf{43.8} & \textbf{46.4} & \textbf{21.9} & 59.1 & 34.4 \\
\midrule
Qwen3.5-9B (baseline) & 39.5 & 21.6 & 47.7 & 21.9 & 29.0 & 15.6 & 41.7 & 27.3 \\
\rowcolor{black!5}
\officemodel{} (ours) & \textbf{60.7} & \textbf{35.4} & 71.6 & 40.6 & 40.9 & 18.8 & \textbf{69.5} & \textbf{46.9} \\
$\Delta$ (ours $-$ base) & \textbf{+21.2} & \textbf{+13.8} & +23.9 & +18.7 & +11.9 & +3.2 & +27.8 & +19.6 \\
\midrule
& \multicolumn{2}{c}{\textbf{$k=1$ (24)}} & \multicolumn{2}{c}{\textbf{$k=2$ (24)}} & \multicolumn{2}{c}{\textbf{$k=4$ (24)}} & \multicolumn{2}{c}{\textbf{$k=6$ (24)}} \\
\cmidrule(lr){2-3}\cmidrule(lr){4-5}\cmidrule(lr){6-7}\cmidrule(lr){8-9}
\textbf{System} & Score & SR & Score & SR & Score & SR & Score & SR \\
\midrule
Qwen3.5-9B (baseline) & 48.5 & 48.5 & 46.4 & 27.7 & 37.0 & 8.3 & 26.0 & 1.9 \\
\rowcolor{black!5}
\officemodel{} (ours) & \textbf{62.5} & \textbf{62.5} & \textbf{66.7} & \textbf{45.8} & \textbf{57.3} & \textbf{20.8} & \textbf{56.2} & \textbf{12.5} \\
$\Delta$ (ours $-$ base) & +14.0 & +14.0 & +20.3 & +18.1 & +20.3 & +12.5 & \textbf{+30.2} & \textbf{+10.6} \\
\bottomrule
\end{tabular}
\end{table}

\paragraph{Synthetic RL transfers across four heterogeneous external benchmarks.}
Two epochs (32 updates) on \officedataset{} produce consistent gains across all four external benchmarks (Table~\ref{tab:external}, Figure~\ref{fig:teaser}b): $+18.8$ on SpreadsheetBench Verified, $+20.0$ on PPT-Eval success rate, $+6.7$ on WordEval, and $+2.0$ completion on OmegaUse-OfficeVal.
Across all four suites, \officemodel{} outperforms the larger open-weight Qwen3.5-35B-A3B on every primary metric (60.8\% vs.\ 60.0\% on SpreadsheetBench Verified, 52.5\% vs.\ 50.0\% on PPT-Eval, 19.8\% vs.\ 19.6\% on WordEval, and 7.4\% vs.\ 6.2\% on OmegaUse-OfficeVal).
These suites use independent documents and distinct evaluators: recalculated golden workbooks, a rubric-based VLM judge, desktop Microsoft Word over COM, and per-task executable scripts across Word, Excel, and PowerPoint.
Consistent gains across all four confirm that the policy learns transferable editing skills rather than overfitting to \officerules{}, even across languages and multi-file workflows.
Improvements are strongest on Excel, PowerPoint, and localized edits, while Word (especially compositional WordEval) and long-horizon OmegaUse-OfficeVal workflows show smaller overall gains (\S\ref{sec:exp-behaviour}).
All gains come without human demonstrations, scraped benchmark files, or a learned reward model.

\begin{figure}[t]
  \centering
  \includegraphics[width=\textwidth]{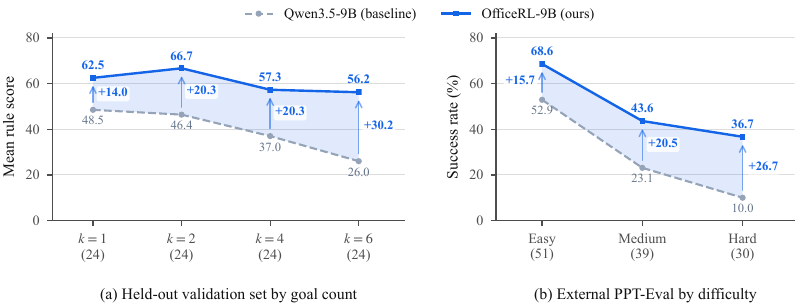}
  \caption{RL gains widen with task complexity both in-distribution and externally.  (a)~Held-out validation mean rule score across goal counts $k\in\{1,2,4,6\}$ (24 tasks per slice, Table~\ref{tab:val}).  (b)~External PPT-Eval success rate across official difficulty tiers (Easy: 51, Medium: 39, Hard: 30).}
  \label{fig:scaling}
\end{figure}

\paragraph{Gains widen with task complexity, both in-distribution and externally.}
On the held-out validation set (Table~\ref{tab:val}, Figure~\ref{fig:teaser}a), \officemodel{} raises the mean rule score by $+21.2$ points and strict success rate by $+13.8$ points, also surpassing Qwen3.5-35B-A3B overall (60.7 vs.\ 60.1 score; 35.4\% vs.\ 33.3\% SR) and mirroring the external ranking across applications.
More importantly, the RL advantage grows steadily as tasks require more coordinated edits (Figure~\ref{fig:scaling}).
As goal count increases from $k=1$ to $k=6$, the baseline's strict success rate drops sharply from 48.5\% to 1.9\%.
In contrast, \officemodel{} more than doubles its score margin to $+30.2$ points and lifts $k=6$ strict success rate by $6.6\times$.
The same trend appears out of distribution on PPT-Eval, where the gain widens from $+15.7$ points on Easy slides to $+26.7$ points on Hard slides, lifting Hard success rate $3.7\times$ (from 10.0\% to 36.7\%).
This shows that multi-goal RL strengthens sustained multi-step execution rather than isolated single-edit shortcuts.

\subsection{Analysis of Agent Behavior}
\label{sec:exp-behaviour}

\begin{table}[t]
\caption{Behavioral shift on the held-out validation set and external benchmarks.
All rates are percentages; \emph{Score} in~(b) is pass rate (SpreadsheetBench Verified, WordEval), success rate (PPT-Eval), or mean rubric completion (OmegaUse-OfficeVal); \emph{Turns} is mean turns/episode; \emph{Zeroed} is the share of validation episodes zeroed by a whole-file integrity check; \emph{Saves} is target-file write turns/episode; and \emph{LO render} and \emph{Read(img)} are the shares invoking LibreOffice rendering/recalculation or reading a rendered image \emph{after} their first save.}
\label{tab:behaviour}
\centering
\footnotesize
\setlength{\tabcolsep}{3.5pt}
\begin{tabular}{lcccccc}
\toprule
\multicolumn{7}{l}{\emph{(a) Held-out validation set (96 tasks): two-phase training dynamics}} \\
\textbf{System} & \textbf{Score} & \textbf{SR} & \textbf{Turns} & \textbf{Finished} & \textbf{Turn cap} & \textbf{Zeroed} \\
\midrule
Qwen3.5-9B (baseline) & 39.5 & 21.6 & 73.2 & 90.1 & 8.2 & 19.5 \\
\officemodel{} (step~16) & 56.3 & 32.3 & 73.8 & 93.8 & \textbf{1.0} & 2.1 \\
\rowcolor{black!5}
\officemodel{} (step~32) & \textbf{60.7} & \textbf{35.4} & 112.1 & 70.8 & 27.1 & \textbf{1.0} \\
\midrule
\multicolumn{7}{l}{\emph{(b) External benchmarks (1,262 paired tasks): emergent edit--render--inspect workflow}} \\
\textbf{Benchmark / System} & \textbf{Score} & \textbf{Turns} & \textbf{Saves} & \textbf{LO render} & \textbf{Read(img)} & \textbf{Finished} \\
\midrule
SpreadsheetBench Verif.\ (400) -- Base & 42.0 & 21.6 & 4.9 & 21.0 & 11.8 & 99.5 \\
\rowcolor{black!5}
\quad \officemodel{} & \textbf{60.8} & 64.5 & 9.9 & \textbf{86.0} & \textbf{80.8} & 95.8 \\
\addlinespace[2pt]
PPT-Eval (120) -- Base & 32.5 & 44.4 & 9.6 & 42.5 & 24.2 & 99.2 \\
\rowcolor{black!5}
\quad \officemodel{} & \textbf{52.5} & 107.7 & 14.0 & \textbf{95.0} & \textbf{83.3} & 92.5 \\
\addlinespace[2pt]
WordEval (642) -- Base & 13.1 & 52.5 & 10.6 & 58.9 & 36.9 & 97.2 \\
\rowcolor{black!5}
\quad \officemodel{} & \textbf{19.8} & 113.2 & 12.8 & \textbf{97.4} & \textbf{90.0} & 66.8 \\
\addlinespace[2pt]
OmegaUse-OfficeVal (100) -- Base & 5.3 & 81.1 & 20.2 & 85.0 & 44.0 & 93.0 \\
\rowcolor{black!5}
\quad \officemodel{} & \textbf{7.4} & 153.7 & 25.3 & \textbf{91.0} & \textbf{83.0} & 63.0 \\
\bottomrule
\end{tabular}
\end{table}

\begin{figure}[t]
  \centering
  \includegraphics[width=\textwidth]{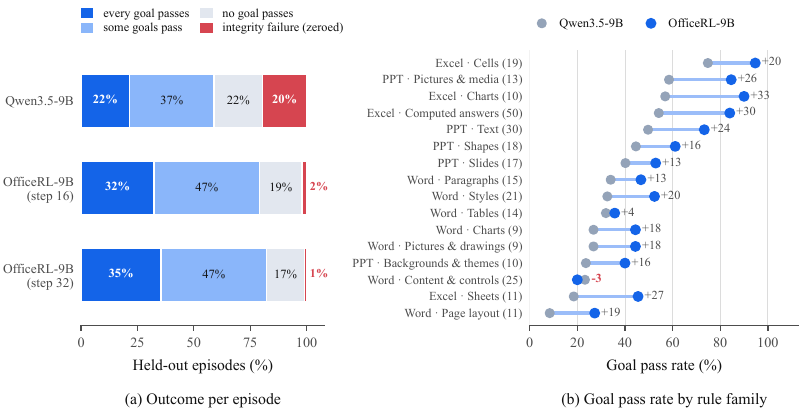}
  \caption{Held-out validation outcome profile (96 tasks).  (a)~Outcome per episode for Qwen3.5-9B, \officemodel{} (step~16), and \officemodel{} (step~32): integrity failures drop from 19.5\% to 2.1\% and 1.0\%.  (b)~Goal pass rate by rule family (16 families with $\ge 8$ validation goals; count in parentheses), before (grey) and after (blue) training, by each rule's own verdict.}
  \label{fig:failures}
\end{figure}

\paragraph{An emergent edit--render--inspect workflow.}
Across all four external benchmarks (Table~\ref{tab:behaviour}b), RL shifts the agent from quick, one-shot scripting to an iterative \emph{edit--render--inspect} workflow.
After saving its first draft, \officemodel{} routinely runs LibreOffice to recalculate or render the file (86\%--97\% of episodes, up from 21\%--85\%) and opens the rendered screenshots with \texttt{Read} to inspect its own edits (81\%--90\%, a $1.9\times$--$6.8\times$ increase).
SpreadsheetBench task~\texttt{52233} illustrates why this matters (Appendix~\ref{app:trajectory}).
Asked to fix a draggable lookup-sum formula, the baseline leaves a single-column range that evaluates to \texttt{\#REF!}, prints only the formula text, and submits without checking the result.
\officemodel{} instead rewrites the formula with \texttt{OFFSET}/\texttt{MATCH}, renders the workbook to PNG via LibreOffice, and visually checks every computed total against the raw table across two inspection passes before submitting.
Because this self-verification habit relies on no task-specific rule, it transfers directly across unseen benchmarks and evaluators.

\paragraph{Integrity failures drop sharply without scorer exploitation.}
Before training, whole-file integrity checks zero out 19.5\% of validation episodes (Figure~\ref{fig:failures}a), mostly due to lost content, unparseable XML, malformed package parts, or recalculation failures.
RL eliminates 95\% of these broken submissions.
Zeroed episodes fall to 2.1\% at step~16 and 1.0\% (1/96, a single anti-imitation failure) at step~32, with preservation, XML, package, and recalculation failures all reaching zero.
Combined with consistent gains on four independent evaluators, this confirms that the policy earns reward through valid in-place edits rather than gaming \officerules{}.

\paragraph{Two-phase dynamics explain WordEval's and OmegaUse-OfficeVal's smaller primary-metric gains.}
Comparing step~16 and step~32 separates capability growth from late-stage turn bloat (Table~\ref{tab:behaviour}a, Figure~\ref{fig:dynamics_app}a).
Epoch~1 already delivers nearly 80\% of the validation gain and cuts integrity failures from 19.5\% to 2.1\% while keeping mean episode length nearly unchanged; turn-cap hits drop from 8.2\% to 1.0\%.
In Epoch~2, because capped rollouts carry no discount or length penalty, the policy over-iterates on hard tasks, pushing validation turn-cap hits to 27.1\% (34.4\% on Word).
This turn bloat helps explain the smaller primary-metric gains on WordEval and OmegaUse-OfficeVal.
On episodes where \officemodel{} finishes on its own (66.8\% of WordEval tasks), its WordEval pass rate more than doubles over finished baseline episodes, rising from 13.5\% to 29.1\% with no missing files.
And on self-finished OmegaUse-OfficeVal episodes (63.0\%), completion likewise rises from 4.9\% to 8.1\%.

\paragraph{The remaining bottleneck is the tool layer, especially for Word.}
Evaluating each rule independently before whole-file integrity checks, the validation goal pass rate rises from 40.0\% to 59.3\% overall.
Gains are steep on Excel and PowerPoint but narrower on Word (Figure~\ref{fig:failures}b), closely tracking the Python libraries.
Rule families with clean write APIs in \texttt{openpyxl} and \texttt{python-pptx}, including charts, computed answers, sheets, cells, text, and media, improve by 20--33 percentage points.
On Word, \emph{Styles}, \emph{Page layout}, \emph{Pictures \& drawings}, and \emph{Charts} improve clearly, whereas the two largest families stagnate or regress slightly: \emph{Content \& controls} (25 goals, $-3$ points) and \emph{Tables} (14 goals, $+4$ points).
Because \texttt{python-docx} exposes thin abstractions for content controls, document properties, and complex table styling, agents fall back to fragile raw \texttt{w:} XML edits, triggering retry loops, turn-cap hits, and weak compositional WordEval scores.
Where reliable write primitives exist, two epochs of synthetic RL already yield large transferable gains.
Limited document-editing APIs are now the main bottleneck.

\section{Limitations}
\label{sec:limitations}

First, \textsc{OfficeRL} scores conformance to edit specifications rather than content or aesthetic quality.
Grading visual design would require a judge model and give up deterministic verification.
Second, compute constraints limited our experiments to one 9B policy and a 525-task training set \officedataset{}.
Third, Epoch~2 introduces turn bloat on hard tasks, which discounting capped rollouts or adding a length-aware baseline could mitigate.
Finally, OOXML features lacking native Python write APIs remain the hardest both to synthesize and to master during RL.
We leave \emph{real-doc} RL comparisons, training larger models on longer schedules, broader frontier-model evaluations, and general non-editing benchmarks to future work.

\section{Conclusion}
\label{sec:conclusion}

We presented \textsc{OfficeRL}, to our knowledge the first open environment unifying Word, Excel, and PowerPoint editing under a single verifiable OOXML task class.
Because \officerules{} grades the saved file deterministically, the same scorer both certifies synthesized training tasks and supplies the RL reward.
After two epochs of training on \officedataset{}, \officemodel{} outperforms
its Qwen3.5-9B base model by 21.2 points on held-out validation and improves
across all four external benchmarks, gaining 18.8 points on SpreadsheetBench
Verified, 20.0 on PPT-Eval, 6.7 on WordEval, and 2.0 on the completion
metric of OmegaUse-OfficeVal. It also outperforms the larger open-weight
Qwen3.5-35B-A3B model on held-out validation and all four external benchmarks.
Training also eliminates 95\% of integrity failures and induces a transferable \emph{edit--render--inspect} workflow.
We release all assets openly as a reproducible foundation for follow-up research to close the remaining gap between agents and humans in everyday Office work.

\bibliography{references}

@inproceedings{drouin2024workarena,
  title        = {{WorkArena}: How Capable Are Web Agents at Solving Common Knowledge Work Tasks?},
  author       = {Drouin, Alexandre and Gasse, Maxime and Caccia, Massimo and others},
  booktitle    = {International Conference on Machine Learning (ICML)},
  year         = {2024},
  url          = {https://arxiv.org/abs/2403.07718}
}

@inproceedings{gandhi2026ppteval,
  title        = {{PPT-Eval}: A Benchmark for Computer-Use Agents on {PowerPoint} Tasks},
  author       = {Gandhi, Apurva and Suryanarayanan, Vishwas and Anwar, Raja Hasnain and Shaik, Firoz and Desai, Shubhang and Nguyen, Thong Q. and Raza, Muhammad Taqi and Chowdhary, Vishal and Neubig, Graham},
  booktitle    = {International Conference on Machine Learning (ICML)},
  year         = {2026},
  url          = {https://arxiv.org/abs/2606.31154}
}

@article{ge2024personahub,
  title        = {Scaling Synthetic Data Creation with 1,000,000,000 Personas},
  author       = {Ge, Tao and Chan, Xin and Wang, Xiaoyang and Yu, Dian and Mi, Haitao and Yu, Dong},
  journal      = {arXiv preprint arXiv:2406.20094},
  year         = {2024},
  url          = {https://arxiv.org/abs/2406.20094}
}

@article{lesellier2024browsergym,
  title        = {The {BrowserGym} Ecosystem for Web Agent Research},
  author       = {{Le Sellier De Chezelles}, Thibault and Gasse, Maxime and Drouin, Alexandre and others},
  journal      = {Transactions on Machine Learning Research (TMLR)},
  year         = {2025},
  url          = {https://arxiv.org/abs/2412.05467}
}

@misc{qwen2026qwen35,
  author       = {{Qwen Team}},
  title        = {{Qwen3.5-9B} Model Card},
  year         = {2026},
  howpublished = {\url{https://huggingface.co/Qwen/Qwen3.5-9B}},
  note         = {Official model card; accessed 2026-09-06}
}

@misc{qwen2026qwen35_35b,
  author       = {{Qwen Team}},
  title        = {{Qwen3.5-35B-A3B} Model Card},
  year         = {2026},
  howpublished = {\url{https://huggingface.co/Qwen/Qwen3.5-35B-A3B}},
  note         = {Official model card; accessed 2026-12-02}
}

@article{zheng2025gspo,
  title        = {Group Sequence Policy Optimization},
  author       = {Zheng, Chujie and Liu, Shixuan and Li, Mingze and others},
  journal      = {arXiv preprint arXiv:2507.18071},
  year         = {2025},
  url          = {https://arxiv.org/abs/2507.18071}
}

@article{shao2024deepseekmath,
  title        = {{DeepSeekMath}: Pushing the Limits of Mathematical Reasoning in Open Language Models},
  author       = {Shao, Zhihong and Wang, Peiyi and Zhu, Qihao and others},
  journal      = {arXiv preprint arXiv:2402.03300},
  year         = {2024},
  url          = {https://arxiv.org/abs/2402.03300}
}

@article{wang2024officebench,
  title        = {{OfficeBench}: Benchmarking Language Agents across Multiple Applications for Office Automation},
  author       = {Wang, Zilong and Cui, Yuedong and Zhong, Li and Zhang, Zimin and Yin, Da and Lin, Bill Yuchen and Shang, Jingbo},
  journal      = {arXiv preprint arXiv:2407.19056},
  year         = {2024},
  url          = {https://arxiv.org/abs/2407.19056}
}

@inproceedings{xie2024osworld,
  title        = {{OSWorld}: Benchmarking Multimodal Agents for Open-Ended Tasks in Real Computer Environments},
  author       = {Xie, Tianbao and Zhang, Danyang and Chen, Jixuan and others},
  booktitle    = {Advances in Neural Information Processing Systems (NeurIPS)},
  year         = {2024},
  url          = {https://arxiv.org/abs/2404.07972}
}

@inproceedings{zhu2026spreadsheetbench2,
  title        = {{SpreadsheetBench 2}: Evaluating Agents on End-to-End Business Spreadsheet Workflows},
  author       = {Zhu, Jian and Zhang, Yuzheng and Ma, Zeyao and others},
  booktitle    = {Advances in Neural Information Processing Systems (NeurIPS)},
  year         = {2026},
  url          = {https://arxiv.org/abs/2606.29955}
}

@inproceedings{pan2024swegym,
  title        = {Training Software Engineering Agents and Verifiers with {SWE-Gym}},
  author       = {Pan, Jiayi and Wang, Xingyao and Neubig, Graham and Jaitly, Navdeep and Ji, Heng and Suhr, Alane and Zhang, Yizhe},
  booktitle    = {International Conference on Machine Learning (ICML)},
  year         = {2025},
  url          = {https://arxiv.org/abs/2412.21139}
}

@inproceedings{yang2025swesmith,
  title        = {{SWE-smith}: Scaling Data for Software Engineering Agents},
  author       = {Yang, John and Lieret, Kilian and Jimenez, Carlos E. and Wettig, Alexander and Khandpur, Kabir and Zhang, Yanzhe and Hui, Binyuan and Press, Ofir and Schmidt, Ludwig and Yang, Diyi},
  booktitle    = {Advances in Neural Information Processing Systems (NeurIPS)},
  year         = {2025},
  url          = {https://arxiv.org/abs/2504.21798}
}

@inproceedings{wei2025swerl,
  title        = {{SWE-RL}: Advancing {LLM} Reasoning via Reinforcement Learning on Open Software Evolution},
  author       = {Wei, Yuxiang and Duchenne, Olivier and Copet, Jade and Carbonneaux, Quentin and Zhang, Lingming and Fried, Daniel and Synnaeve, Gabriel and Singh, Rishabh and Wang, Sida I.},
  booktitle    = {Advances in Neural Information Processing Systems (NeurIPS)},
  year         = {2025},
  url          = {https://arxiv.org/abs/2502.18449}
}

@article{guo2025deepseekr1,
  title        = {{DeepSeek-R1} Incentivizes Reasoning in {LLMs} through Reinforcement Learning},
  author       = {Guo, Daya and Yang, Dejian and Zhang, Haowei and others},
  journal      = {Nature},
  volume       = {645},
  number       = {8081},
  pages        = {633--638},
  year         = {2025},
  url          = {https://doi.org/10.1038/s41586-025-09422-z}
}

@article{yu2025dapo,
  title        = {{DAPO}: An Open-Source {LLM} Reinforcement Learning System at Scale},
  author       = {Yu, Qiying and Zhang, Zheng and Zhu, Ruofei and others},
  journal      = {arXiv preprint arXiv:2503.14476},
  year         = {2025},
  url          = {https://arxiv.org/abs/2503.14476}
}

@inproceedings{li2023sheetcopilot,
  title        = {{SheetCopilot}: Bringing Software Productivity to the Next Level through Large Language Models},
  author       = {Li, Hongxin and Su, Jingran and Chen, Yuntao and Li, Qing and Zhang, Zhaoxiang},
  booktitle    = {Advances in Neural Information Processing Systems (NeurIPS)},
  year         = {2023},
  url          = {https://arxiv.org/abs/2305.19308}
}

@inproceedings{ma2024spreadsheetbench,
  title        = {{SpreadsheetBench}: Towards Challenging Real World Spreadsheet Manipulation},
  author       = {Ma, Zeyao and Zhang, Bohan and Zhang, Jing and Yu, Jifan and Zhang, Xiaokang and Zhang, Xiaohan and Luo, Sijia and Wang, Xi and Tang, Jie},
  booktitle    = {Advances in Neural Information Processing Systems (NeurIPS)},
  year         = {2024},
  url          = {https://arxiv.org/abs/2406.14991}
}

@inproceedings{guo2023pptc,
  title        = {{PPTC Benchmark}: Evaluating Large Language Models for {PowerPoint} Task Completion},
  author       = {Guo, Yiduo and Zhang, Zekai and Liang, Yaobo and Zhao, Dongyan and Duan, Nan},
  booktitle    = {Findings of the Association for Computational Linguistics: ACL},
  year         = {2024},
  url          = {https://arxiv.org/abs/2311.01767}
}

@inproceedings{bonatti2024waa,
  title        = {{Windows Agent Arena}: Evaluating Multi-Modal {OS} Agents at Scale},
  author       = {Bonatti, Rogerio and Zhao, Dan and Bonacci, Francesco and others},
  booktitle    = {International Conference on Machine Learning (ICML)},
  year         = {2025},
  url          = {https://arxiv.org/abs/2409.08264}
}

@inproceedings{yao2023react,
  title        = {{ReAct}: Synergizing Reasoning and Acting in Language Models},
  author       = {Yao, Shunyu and Zhao, Jeffrey and Yu, Dian and Du, Nan and Shafran, Izhak and Narasimhan, Karthik and Cao, Yuan},
  booktitle    = {International Conference on Learning Representations (ICLR)},
  year         = {2023},
  url          = {https://arxiv.org/abs/2210.03629}
}

@inproceedings{lv2026officeeval,
  title        = {Mind the Gap: Can Frontier {LLMs} Pass a Standardized Office Proficiency Exam?},
  author       = {Lv, Tengchao and Zhang, Dongdong and Ding, Jiayu and others},
  booktitle    = {Advances in Neural Information Processing Systems (NeurIPS)},
  year         = {2026},
  url          = {https://arxiv.org/abs/2606.10956}
}

@inproceedings{jimenez2024swebench,
  title        = {{SWE-bench}: Can Language Models Resolve Real-World {GitHub} Issues?},
  author       = {Jimenez, Carlos E. and Yang, John and Wettig, Alexander and Yao, Shunyu and Pei, Kexin and Press, Ofir and Narasimhan, Karthik},
  booktitle    = {International Conference on Learning Representations (ICLR)},
  year         = {2024},
  url          = {https://arxiv.org/abs/2310.06770}
}

@inproceedings{qi2026dppo,
  title        = {Rethinking the Trust Region in {LLM} Reinforcement Learning},
  author       = {Qi, Penghui and Zhou, Xiangxin and Liu, Zichen and Pang, Tianyu and Du, Chao and Lin, Min and Lee, Wee Sun},
  booktitle    = {International Conference on Machine Learning (ICML)},
  year         = {2026},
  url          = {https://arxiv.org/abs/2602.04879}
}

@inproceedings{liu2025drgrpo,
  title        = {Understanding {R1-Zero}-Like Training: A Critical Perspective},
  author       = {Liu, Zichen and Chen, Changyu and Li, Wenjun and Qi, Penghui and Pang, Tianyu and Du, Chao and Lee, Wee Sun and Lin, Min},
  booktitle    = {Conference on Language Modeling (COLM)},
  year         = {2025},
  url          = {https://arxiv.org/abs/2503.20783}
}

@article{zhou2026officeval,
  title        = {{OmegaUse-OfficeVal}: Benchmarking {LLM} Agents on Long-Horizon Office-Suite Tasks with Economic Grounding},
  author       = {Zhou, Jingbo and Zhao, Yusai and Bao, Qi and others},
  journal      = {arXiv preprint arXiv:2607.27155},
  year         = {2026},
  url          = {https://arxiv.org/abs/2607.27155}
}

@inproceedings{sheng2024hybridflow,
  title        = {{HybridFlow}: A Flexible and Efficient {RLHF} Framework},
  author       = {Sheng, Guangming and Zhang, Chi and Ye, Zilingfeng and Wu, Xibin and Zhang, Wang and Zhang, Ru and Peng, Yanghua and Lin, Haibin and Wu, Chuan},
  booktitle    = {European Conference on Computer Systems (EuroSys)},
  year         = {2025},
  url          = {https://arxiv.org/abs/2409.19256}
}

@inproceedings{kwon2023vllm,
  title        = {Efficient Memory Management for Large Language Model Serving with {PagedAttention}},
  author       = {Kwon, Woosuk and Li, Zhuohan and Zhuang, Siyuan and Sheng, Ying and Zheng, Lianmin and Yu, Cody Hao and Gonzalez, Joseph E. and Zhang, Hao and Stoica, Ion},
  booktitle    = {ACM Symposium on Operating Systems Principles (SOSP)},
  year         = {2023},
  url          = {https://arxiv.org/abs/2309.06180}
}

@article{shoeybi2019megatron,
  title        = {{Megatron-LM}: Training Multi-Billion Parameter Language Models Using Model Parallelism},
  author       = {Shoeybi, Mohammad and Patwary, Mostofa and Puri, Raul and LeGresley, Patrick and Casper, Jared and Catanzaro, Bryan},
  journal      = {arXiv preprint arXiv:1909.08053},
  year         = {2019},
  url          = {https://arxiv.org/abs/1909.08053}
}

@article{gandhi2026endless,
  title        = {{Endless Terminals}: Scaling {RL} Environments for Terminal Agents},
  author       = {Gandhi, Kanishk and Garg, Shivam and Goodman, Noah D. and Papailiopoulos, Dimitris},
  journal      = {arXiv preprint arXiv:2601.16443},
  year         = {2026},
  url          = {https://arxiv.org/abs/2601.16443}
}

@inproceedings{merrill2026terminalbench,
  title        = {{Terminal-Bench}: Benchmarking Agents on Hard, Realistic Tasks in Command Line Interfaces},
  author       = {Merrill, Mike A. and Shaw, Alexander G. and Carlini, Nicholas and others},
  booktitle    = {International Conference on Learning Representations (ICLR)},
  year         = {2026},
  url          = {https://arxiv.org/abs/2601.11868}
}

@inproceedings{chen2024sheetagent,
  title        = {{SheetAgent}: Towards a Generalist Agent for Spreadsheet Reasoning and Manipulation via Large Language Models},
  author       = {Chen, Yibin and Yuan, Yifu and Zhang, Zeyu and Zheng, Yan and Liu, Jinyi and Ni, Fei and Hao, Jianye and Mao, Hangyu and Zhang, Fuzheng},
  booktitle    = {ACM Web Conference (WWW)},
  year         = {2025},
  url          = {https://arxiv.org/abs/2403.03636}
}

@article{park2026wordeval,
  title        = {{WordEval}: Evaluating {Word}-Native Operation Fidelity in Document Editing},
  author       = {Park, Jinyoung and Huang, Yupan and Zhang, Shimin and others},
  journal      = {arXiv preprint arXiv:2611.10475},
  year         = {2026},
  url          = {https://arxiv.org/abs/2611.10475}
}

@article{jiang2026docops,
  title        = {{DocOps}: A Verifiable Benchmark for Autonomous Agents in Complex Document Operations},
  author       = {Jiang, Jiazhen and Cao, Boxi and Yan, Lingyong and Lu, Yaojie and Lin, Hongyu and Wang, Shuaiqiang and Yin, Dawei and Han, Xianpei and Sun, Le},
  journal      = {arXiv preprint arXiv:2607.19865},
  year         = {2026},
  url          = {https://arxiv.org/abs/2607.19865}
}

@article{kim2026editppt,
  title        = {{EditPPT}: Structured Execution and Evaluation for Reliable Slide Editing},
  author       = {Kim, Jiheon and Jung, Kyudan and Choo, Jaegul},
  journal      = {arXiv preprint arXiv:2608.20381},
  year         = {2026},
  url          = {https://arxiv.org/abs/2608.20381}
}

@article{chi2026spreadsheetrl,
  title        = {{Spreadsheet-RL}: Advancing Large Language Model Agents on Realistic Spreadsheet Tasks via Reinforcement Learning},
  author       = {Chi, Banghao and Xie, Yining and Wu, Mingyuan and others},
  journal      = {arXiv preprint arXiv:2605.22642},
  year         = {2026},
  url          = {https://arxiv.org/abs/2605.22642}
}

@article{xie2026present,
  title        = {Building Presentation Intelligence for High-Quality Slide Generation},
  author       = {Xie, Yuhang and Li, Cheng and Li, Chenliang and Xu, Mingyu and Sun, Mingwei and Zheng, Suhang and Yan, Ming and Xu, Xiaoxiao and Qu, Lin},
  journal      = {arXiv preprint arXiv:2610.30888},
  year         = {2026},
  url          = {https://arxiv.org/abs/2610.30888}
}

@misc{pptxgym,
  author       = {{pptxgym}},
  title        = {pptxgym: Validated Computer-Use Tasks from Real {PowerPoint} Decks},
  year         = {2026},
  howpublished = {\url{https://pypi.org/project/pptxgym/}},
  note         = {Package; accessed 2026-11-17}
}

@inproceedings{xiong-etal-2026-aapo,
  title        = {{AAPO}: Enhancing the Reasoning Capabilities of {LLMs} with Advantage Margin},
  author       = {Xiong, Jian and Zhou, Jingbo and Ye, Jingyong and Huang, Qiang and Dou, Dejing},
  booktitle    = {Annual Meeting of the Association for Computational Linguistics (ACL)},
  year         = {2026},
  url          = {https://aclanthology.org/2026.acl-long.1131/}
}

@misc{bonamy2026codexharness,
  author       = {Bonamy, Nicolas and Choi, Derrick},
  title        = {{Codex} as a Platform: Build on the Open Agent Harness},
  year         = {2026},
  month        = aug,
  howpublished = {OpenAI Developers},
  url          = {https://developers.openai.com/blog/codex-as-a-platform},
  note         = {Accessed 2026-12-07}
}

@inproceedings{zheng2025pptagent,
  title     = {{PPTAgent}: Generating and Evaluating Presentations Beyond Text-to-Slides},
  author    = {Zheng, Hao and Guan, Xinyan and Kong, Hao and Zhang, Wenkai
               and Zheng, Jia and Zhou, Weixiang and Lin, Hongyu and Lu, Yaojie
               and Han, Xianpei and Sun, Le},
  booktitle = {Proceedings of the 2025 Conference on Empirical Methods in Natural Language Processing},
  year      = {2025},
  pages     = {14402--14418},
  doi       = {10.18653/v1/2025.emnlp-main.728},
  url       = {https://aclanthology.org/2025.emnlp-main.728/}
}

@inproceedings{ge2025autopresent,
  title     = {{AutoPresent}: Designing Structured Visuals from Scratch},
  author    = {Ge, Jiaxin and Wang, Zora Zhiruo and Zhou, Xuhui and Peng, Yi-Hao
               and Subramanian, Sanjay and Tan, Qinyue and Sap, Maarten
               and Suhr, Alane and Fried, Daniel and Neubig, Graham and Darrell, Trevor},
  booktitle = {Proceedings of the IEEE/CVF Conference on Computer Vision and Pattern Recognition},
  year      = {2025},
  pages     = {2902--2911},
  doi       = {10.1109/CVPR52734.2025.00276}
}
\bibliographystyle{colm2024_conference}

\clearpage
\appendix

\section{Dataset and Synthesis Pipeline Details}
\label{app:pipeline}

\subsection{Dataset and Validation Set Composition}

Every goal in \officedataset{} and its held-out validation set is drawn from the same catalog snapshot and graded by the same scorer revision: 675 rules across 104 groups.
Excluding the three file-existence groups (\texttt{office\_student\_file\_exists}) and one layout-dependent PowerPoint rule (\texttt{ppt\_slide\_aspect\_ratio}) leaves 101 groups and 671 goal-eligible rules.
For each goal, we sample a rule group for the task's application proportionally to its catalog weight and draw one eligible rule uniformly without replacement.
The \emph{synth-doc} route keeps full catalog weights because the Generator builds the initial document to match the draw.
By contrast, the \emph{real-doc} route scales each weight by source-file object eligibility and drops groups with factor~0.

\begin{figure}[htbp]
  \centering
  \includegraphics[width=\textwidth]{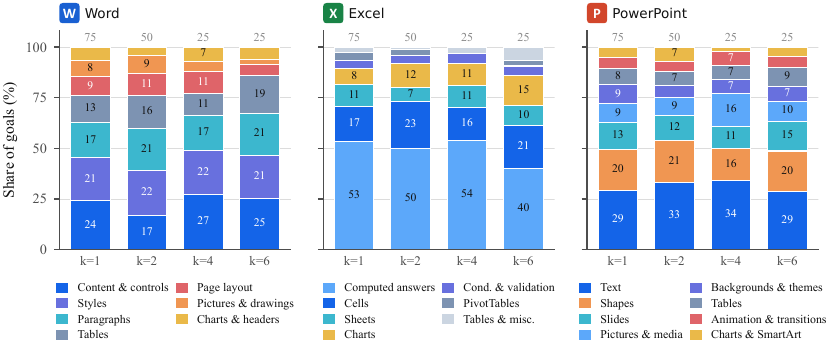}
  \caption{Realized rule-family composition of \officedataset{} per application and goal count $k$.  Bars give the share of goals; numbers above each bar give that cell's task count.}
  \label{fig:composition}
\end{figure}

Table~\ref{tab:realized} summarizes \officedataset{} and the disjoint 96-task validation set, both drawn uniformly from the kept pool of the same \emph{synth-doc} run.
In validation, 178 of 217 distinct rules also appear in \officedataset{}, covering 85\% of validation goals, so validation gains measure in-distribution generalization.
Table~\ref{tab:families} organizes the 101 eligible rule groups into families, and Figure~\ref{fig:composition} plots each family's goal share across $k$.
Because sampling follows catalog weights rather than uniform rule counts, high-utility families take larger shares: on Excel, computed-answer rules represent 28 of 203 cataloged rules yet account for 48.0\% of scored goals.

\begin{table}[htbp]
\caption{Composition of \officedataset{} (training set) and the disjoint held-out validation set by application and goal count $k$.  \emph{Goals} counts scored goals ($k$ per task, one rule each); \emph{Rules} counts distinct rules exercised (for Val, the number also appearing in \officedataset{} is shown in parentheses).}
\label{tab:realized}
\centering
\small
\setlength{\tabcolsep}{5pt}
\begin{tabular}{@{}llrrrrrrr@{}}
\toprule
& & \multicolumn{4}{c}{\textbf{Tasks by $k$}} & & & \\
\cmidrule(lr){3-6}
\textbf{Split} & \textbf{Application} & $k{=}1$ & $k{=}2$ & $k{=}4$ & $k{=}6$ & \textbf{Total} & \textbf{Goals} & \textbf{Rules} \\
\midrule
\multirow{4}{*}{\officedataset{}} & Excel & 75 & 50 & 25 & 25 & 175 & 425 & 138 \\
 & Word & 75 & 50 & 25 & 25 & 175 & 425 & 188 \\
 & PowerPoint & 75 & 50 & 25 & 25 & 175 & 425 & 167 \\
\cmidrule(lr){2-9}
 & \textbf{Train Total} & \textbf{225} & \textbf{150} & \textbf{75} & \textbf{75} & \textbf{525} & \textbf{1,275} & \textbf{493} \\
\midrule
\multirow{4}{*}{Held-out Val} & Excel & 8 & 8 & 8 & 8 & 32 & 104 & 61 (55) \\
 & Word & 8 & 8 & 8 & 8 & 32 & 104 & 81 (66) \\
 & PowerPoint & 8 & 8 & 8 & 8 & 32 & 104 & 75 (57) \\
\cmidrule(lr){2-9}
 & \textbf{Val Total} & \textbf{24} & \textbf{24} & \textbf{24} & \textbf{24} & \textbf{96} & \textbf{312} & \textbf{217 (178)} \\
\bottomrule
\end{tabular}
\end{table}

\begin{table}[htbp]
\caption{The goal-eligible rule groups in \officerules{} grouped into families.}
\label{tab:families}
\centering
\small
\begin{tabularx}{\textwidth}{@{}lXrr@{}}
\toprule
\textbf{App} & \textbf{Family} & \textbf{Groups} & \textbf{Rules} \\
\midrule
Excel & Computed answers: aggregates, lookups, per-record values, restructuring & 9 & 28 \\
& Cells: values, formulas, number formats, paint, styles, rows and columns & 7 & 57 \\
& Sheets: data, names, print setup, views & 5 & 40 \\
& Charts & 8 & 35 \\
& Cond.\ \& validation: conditional formats, data bars, data validation & 3 & 16 \\
& PivotTables & 3 & 8 \\
& Tables \& misc.: tables, sparklines, links, metadata, protection, drawings & 6 & 19 \\
\midrule
Word & Content \& controls: document content, text format, controls, properties & 5 & 42 \\
& Styles & 4 & 38 \\
& Paragraphs: alignment, spacing, format, borders, notes and fields & 5 & 49 \\
& Tables & 4 & 49 \\
& Page layout: layout, numbering, decoration & 3 & 15 \\
& Pictures \& drawings & 4 & 17 \\
& Charts \& headers: charts; headers, footers, watermarks & 6 & 22 \\
\midrule
PowerPoint & Text: content, character format, paragraphs & 3 & 34 \\
& Shapes: placement, drawing, format, text boxes & 5 & 43 \\
& Slides: adding, moving, layout, hiding, settings, notes, links & 4 & 27 \\
& Pictures \& media: pictures, audio, video & 3 & 25 \\
& Backgrounds \& themes: backgrounds, masters, themes & 4 & 28 \\
& Tables & 3 & 20 \\
& Animation \& transitions & 3 & 27 \\
& Charts \& SmartArt & 4 & 32 \\
\midrule
\multicolumn{2}{@{}l}{\textbf{Total}} & \textbf{101} & \textbf{671} \\
\bottomrule
\end{tabularx}
\end{table}

\subsection{Pipeline Stages}
\label{app:stages}

Expanding the workflow in \S\ref{sec:synthesis}, every candidate passes through six ordered stages under the deterministic Python orchestrator.
Neither the Generator nor the Auditor can spawn subagents, and we keep a full audit trail of events, plans, verification logs, Auditor reports, and $d^\star$ for every candidate, whether kept or dropped:
\begin{enumerate}[leftmargin=1.4em,itemsep=2pt]
  \item \textbf{Source provision.}  The \emph{synth-doc} route supplies up to three style-reference page PNGs alongside the persona and pre-made Office seeds (SmartArt, PivotTables, and slicers).  The \emph{real-doc} route draws one unused Common Crawl document after stripping macros and author metadata, filtering for target language and PII, and enforcing size and content checks (\S\ref{sec:synthesis}).
  \item \textbf{Rule selection.}  An infeasible draw fails the candidate rather than resampling toward easier checks (weighting as in the preceding subsection).
  \item \textbf{Planning.}  The Generator also sees each selected rule's scorer implementation; subsequent repairs may revise wording, bindings, and artifacts, but never the rule assignment.
  \item \textbf{Initial-document build and freeze.}  Once deterministic checks pass, the Auditor reviews a read-only copy of the plan, renders, and file using its review prompt (Appendix~\ref{app:prompts}); acceptance freezes $d_0$ and the task specification.
  \item \textbf{Gold build.}  Because the specification is frozen, gold-stage repairs may modify only $d^\star$ while preserving unrelated content.
  \item \textbf{Publication.}  Passing candidates export only $d_0$, the natural-language instruction, and the scoring configuration.
\end{enumerate}

\subsection{Audit of Task Fidelity}
\label{app:fidelity}

To verify that instructions accurately specify what \officerules{} grades, one author manually audited a stratified sample of 48 kept tasks (16 per application across $k\in\{1,2,4,6\}$, 130 scored goals in total).
For each goal, we inspected the instruction, initial document $d_0$, rule parameters, and gold document $d^\star$ against two binary questions:
\begin{enumerate}[leftmargin=1.4em,itemsep=2pt]
  \item Does the instruction unambiguously state the required effect or anchor it to an existing element in $d_0$?
  \item Does the rule over-constrain any free choice that the instruction leaves open?
\end{enumerate}

Across all 130 goals, we found zero unstated requirements and zero over-constrained choices.
Every scored parameter was either stated explicitly in the prompt or anchored to an existing document object.

\section{Scorer Mechanics and Integrity}
\label{app:integrity}

\subsection{Whole-File Integrity Checks and Recalculation Mechanics}
\label{app:scorer}

Table~\ref{tab:wholefile} details the five whole-file integrity checks introduced in \S\ref{sec:taskdef} together with the failures or exploits each blocks.
Because Python authoring libraries write formula strings without cached results, rules that read computed values grade a copy recalculated by headless LibreOffice inside the episode's Docker sandbox.
All other rules and whole-file integrity checks inspect the agent's raw saved bytes, so LibreOffice serialization quirks cannot mask broken markup.
Content preservation compares extracted text windows rather than raw package parts.
This blocks blank-file rebuilds while tolerating library resaves, though it cannot detect a rebuild that copies all original text verbatim.

\begin{table}[t]
\caption{Criteria and blocked failure modes for the five whole-file integrity checks in \officerules{}.  Defects already present in $d_0$ are exempted so inherited quirks never penalize valid edits.}
\label{tab:wholefile}
\centering
\footnotesize
\setlength{\tabcolsep}{4pt}
\begin{tabularx}{\textwidth}{@{}%
  >{\raggedright\arraybackslash}p{2.3cm}%
  >{\raggedright\arraybackslash}p{7.4cm}%
  >{\raggedright\arraybackslash}X@{}}
\toprule
\textbf{Check} & \textbf{Core criterion} & \textbf{Failure / exploit blocked} \\
\midrule
Content preservation & Retains $\ge 40\%$ of $d_0$'s overlapping 8-character windows over extracted text and non-derived cell values. & Throwing away $d_0$ and building a minimal blank file that satisfies only the scored property. \\
\addlinespace[2pt]
XML \& content types & Every \texttt{.xml}/\texttt{.rels} ZIP entry parses cleanly (no \texttt{DOCTYPE}), and \texttt{[Content\_Types].xml} assigns a valid main-document MIME type. & Malformed XML, undeclared prefixes, or packages Office refuses to open. \\
\addlinespace[2pt]
Package structure & No newly introduced duplicate ZIP member names; \texttt{\_rels/.rels} still targets the canonical main document part. & Appending shadow duplicate parts or redirecting the viewer away from the edited main part. \\
\addlinespace[2pt]
Anti-imitation & Blocks newly added fake or hidden markup (unless requested): duplicate-text overlay shapes, behind-text Word header/footer drawings ($\ge 80\%$ of page width and height), or hidden, $<1\,\mathrm{mm}$, or off-canvas objects. & Visually faking effects with overlay shapes, or planting invisible/off-canvas decoys to satisfy selectors. \\
\addlinespace[2pt]
LibreOffice recalculation & When a task rule reads computed values, forces full formula recalculation via headless LibreOffice and requires a valid \texttt{.xlsx}. & Stale or hand-forged cached formula values, or broken workbooks Calc cannot recalculate. \\
\bottomrule
\end{tabularx}
\end{table}

\subsection{Executable Rule Examples}
\label{app:rule_examples}

\begin{figure}[htbp]
  \centering
  \includegraphics[width=\textwidth]{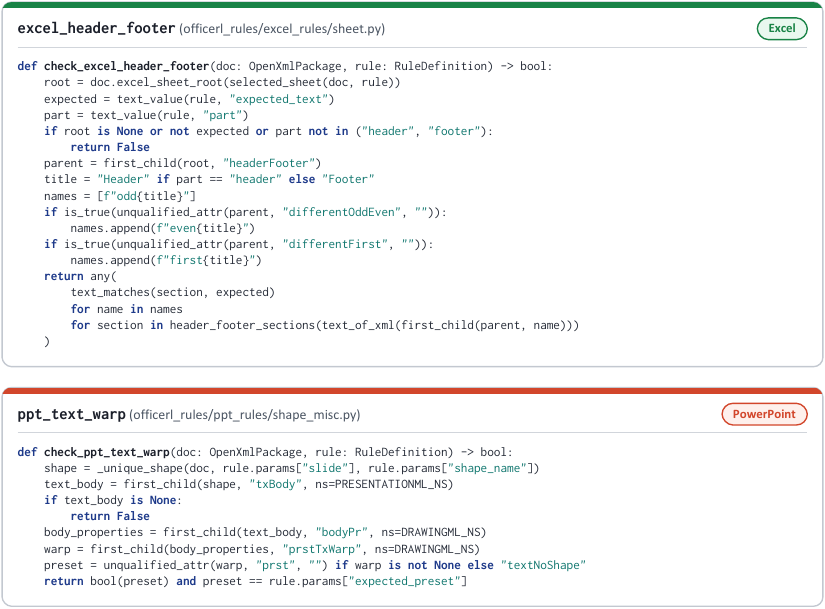}
  \caption{Additional executable rules in \officerules{} for Excel (\texttt{excel\_header\_footer}) and PowerPoint (\texttt{ppt\_text\_warp}).}
  \label{fig:rule_examples_app}
\end{figure}

Alongside the Word rule in Figure~\ref{fig:rule_example}, Figure~\ref{fig:rule_examples_app} shows two further executable rules from \officerules{} for Excel and PowerPoint.
Each rule parses the saved OOXML package directly and encodes specification details that naive markup checks miss: \texttt{excel\_header\_footer} ignores even- and first-page variants unless the worksheet enables them, and \texttt{ppt\_text\_warp} treats an omitted warp element as the default \texttt{textNoShape} preset.

\section{Training and Evaluation Setup}
\label{app:setup}

\subsection{Hyperparameters and Compute}
\label{app:hyper}

Table~\ref{tab:hyper} lists the key model, data, sampling, agent, RL, optimization, sandbox, and compute settings of \officemodel{}.
In our asynchronous implementation of \Eqref{eq:dppo}, letting $\pi_{\mathrm{rollout}}$ denote the asynchronous inference policy (alongside the current trainer policy $\pi_\theta$ and update-start trainer policy $\pi_{\mathrm{old}}$), we minimize the gradient-equivalent surrogate objective
\begin{equation}
\tilde{\mathcal{L}}(\theta)
= -\frac{1}{|\mathcal{B}|\,L_{\max}} \sum_{i\in\mathcal{B}} \sum_{u\in\mathcal{T}_i}
  M_{i,u}\,\rho_{i,u}\,\bar{r}_{i,u}\,A_i\,\log \pi_\theta(y_{i,u}\mid h_{i,u}),
\label{eq:dppo_terms}
\end{equation}
where gradients propagate only through $\log \pi_\theta(y_{i,u}\mid h_{i,u})$, and the binary-TV trust-region mask and per-token importance weights are
\begin{gather*}
M_{i,u} = \begin{cases}
  \mathbb{I}[\pi_\theta(y_{i,u}\mid h_{i,u}) - \pi_{\mathrm{old}}(y_{i,u}\mid h_{i,u}) \le \delta_{\mathrm{high}}], & A_i > 0, \\[2pt]
  \mathbb{I}[\pi_\theta(y_{i,u}\mid h_{i,u}) - \pi_{\mathrm{old}}(y_{i,u}\mid h_{i,u}) \ge -\delta_{\mathrm{low}}], & A_i \le 0,
\end{cases} \\[4pt]
\rho_{i,u} = \min\!\left(\frac{\pi_{\mathrm{old}}(y_{i,u}\mid h_{i,u})}{\pi_{\mathrm{rollout}}(y_{i,u}\mid h_{i,u})},\, \rho_{\max}\right),
\qquad
\bar{r}_{i,u} = \operatorname{sg}\!\bigl[\min\bigl(r_{i,u}(\theta),\, C\bigr)\bigr],
\end{gather*}
with $r_{i,u}(\theta) = \pi_\theta(y_{i,u}\mid h_{i,u})/\pi_{\mathrm{old}}(y_{i,u}\mid h_{i,u})$ from \Eqref{eq:dppo}, stop-gradient operator $\operatorname{sg}[\cdot]$, and indicator $\mathbb{I}[\cdot]$.
Writing $\bar{r}_{i,u}\log \pi_\theta(y_{i,u}\mid h_{i,u})$ recovers the exact gradient of $r_{i,u}(\theta)$ whenever $r_{i,u}(\theta)\le C$, while capping the importance weight at $C$ (truncated importance sampling) rather than zeroing the gradient above $C$.

\begin{table}[ht!]
\caption{Hyperparameters and compute settings of the reported \officemodel{} training run.}
\label{tab:hyper}
\centering
\small
\renewcommand{\arraystretch}{1.0}
\setlength{\tabcolsep}{4pt}
\begin{tabularx}{\textwidth}{@{}ll>{\raggedright\arraybackslash}X@{}}
\toprule
\textbf{Category} & \textbf{Hyperparameter} & \textbf{Value} \\
\midrule
Model & Policy & Qwen3.5-9B (\texttt{bfloat16}, 262,144-token context) \\
\midrule
\multirow{3}{*}{Data} & Training tasks & 525 (\officedataset{}), shuffled \\
 & Batch \& group size & 32 tasks/step $\times$ 8 rollouts (256 rollouts/step) \\
 & Schedule & 2 epochs (32 steps) \\
\midrule
\multirow{2}{*}{Validation} & Tasks & 96 disjoint \emph{synth-doc} tasks (Table~\ref{tab:realized}) \\
 & Evaluation & Checkpoints 0, 16, 32 \\
\midrule
Sampling & Decoding & Temperature 1.0, top-$p$ 1.0, top-$k$ off (identical for training and evaluation) \\
\midrule
\multirow{4}{*}{Agent} & Loop \& tools & ReAct with persistent Bash, \texttt{Read} (text/images), \texttt{Write}, \texttt{Edit}, \texttt{submit} \\
 & Bash timeout & 180\,s per command (terminates on 4th timeout) \\
 & Turn budget & 150 turns \\
 & Token budget & 16,384 tokens/turn; 253,952 tokens/trajectory \\
\midrule
\multirow{2}{*}{Reward} & Rule score & \officerules{} gated score $S(d_T)\in[0,1]$ (\Eqref{eq:score}; 0 if any integrity check fails) \\
 & Issue penalty & $p=0.02$/issue/turn (rejected tool call or timeout), cap $p_{\max}=0.5$ (\Eqref{eq:reward}) \\
\midrule
\multirow{2}{*}{Advantage} & Baseline & Trainable-token-weighted group mean (\Eqref{eq:advantage}); no std.\ normalization \\
 & Zero-variance filter & Groups with 8 identical rule scores evicted and refilled \\
\midrule
\multirow{6}{*}{RL objective} & Loss & DPPO-TV (binary TV, Equations~\ref{eq:dppo}--\ref{eq:dppo_terms}) \citep{qi2026dppo}, no KL penalty or entropy bonus \\
 & $\delta_{\mathrm{low}}$, $\delta_{\mathrm{high}}$ & 0.15, 0.15 \\
 & Importance-ratio cap $C$ & $10^4$ \\
 & Token-sum scale $L_{\max}$ & 253,952 (maximum response length) \\
 & Rollout correction $\rho_{i,u}$ & Token-level truncated IS, cap $\rho_{\max} = 2$ \\
 & Max off-policy span & 3 policy versions (asynchronous rollouts) \\
\midrule
\multirow{3}{*}{Optimization} & Optimizer & Adam, $\beta=(0.9, 0.999)$ \\
 & LR, decay, clip & $10^{-6}$ (constant), weight decay 0.1, gradient clip 1.0 \\
 & Mini-batch update & 8 tasks (64 rollouts), 4 gradient steps per rollout step, one pass per batch \\
\midrule
\multirow{2}{*}{Sandbox} & Container & Network-isolated Docker (4\,GiB RAM, 2 CPUs) \\
 & Software stack & Python 3.12 (\texttt{openpyxl}, \texttt{python-docx}, \texttt{python-pptx}, \texttt{XlsxWriter}, \texttt{lxml}, \texttt{Pillow}, \texttt{pypdf}), LibreOffice 26.2 \\
\bottomrule
\end{tabularx}
\end{table}

\subsection{External Benchmark Rollouts and Evaluation Protocols}
\label{app:external}

Under the shared evaluation protocol of \S\ref{sec:eval-setup} (system prompt in Appendix~\ref{app:prompts}), predictions are graded offline using each benchmark's official evaluator.

\paragraph{SpreadsheetBench Verified.}
We evaluate all 400 tasks (275 cell-level, 125 sheet-level) under the 150-turn budget using the official evaluator, which checks predicted answer-range cells against golden workbooks.
Our primary metric recalculates golden workbooks with LibreOffice, keeping all 400 tasks in the denominator and scoring missing files as~0.
Scoring against raw golden workbooks yields a slightly larger $+20.0$-point gain, from 42.5\% to 62.5\%.

\paragraph{PPT-Eval.}
We evaluate all 120 slide-editing tasks (51 Easy, 39 Medium, 30 Hard) with no turn cap and a 1,800\,s wall-clock limit under PPT-Eval's expected workspace layout.
Predictions are graded by PPT-Eval's official VLM rubric judge, which combines programmatic assertions and visual slide rubrics into binary task success and a continuous score.
All evaluated policies are graded under local LibreOffice slide rendering (unverified tasks score~0).

\paragraph{WordEval.}
We evaluate all 642 tasks (546 atomic, 96 compositional) under the 150-turn budget using the official Microsoft Word COM evaluator (\texttt{word\_object} mode; missing files score~0) and report overall case pass rate.
On \officemodel{}, only 4 episodes (0.6\%) hit evaluator errors, within WordEval's 1\% gate.
On Qwen3.5-9B and Qwen3.5-35B-A3B, 9 (1.4\%) and 7 (1.1\%) episodes hit evaluator errors, slightly above the 1\% gate.
Even if all 9 passed, the 9B baseline would reach at most 14.5\%, well below \officemodel{}'s 19.8\%, and all 7 errors on Qwen3.5-35B-A3B are deterministic (gold-contract, unavailable-observation, or malformed-XML) rather than COM crashes.

\paragraph{OmegaUse-OfficeVal.}
We evaluate all 100 Chinese long-horizon cross-application workflow tasks under OmegaUse-OfficeVal's 200-turn budget, collecting all created or modified Office deliverables under \texttt{/workspace}.
All 100 tasks are graded by the official per-task executable verifiers: the 91 cross-platform verifiers on Linux plus the 9 Windows desktop Office COM verifiers executed sequentially on a Windows VM with Microsoft Office COM enabled.
Following the official scoring contract, a task earns 0 if the dimension-1 format and deliverable-availability gate (\emph{dim1}) fails, and $\max(0,\text{total\_score})/\text{max\_score}$ otherwise; we report mean completion rate and \emph{dim1} pass rate across all 100 tasks.

\section{Additional Training Dynamics and Behavioral Analysis}
\label{app:extra}

\subsection{Episode Length and Zero-Variance Group Filtering}
\label{app:kanalysis}

\begin{figure}[htbp]
  \centering
  \includegraphics[width=\textwidth]{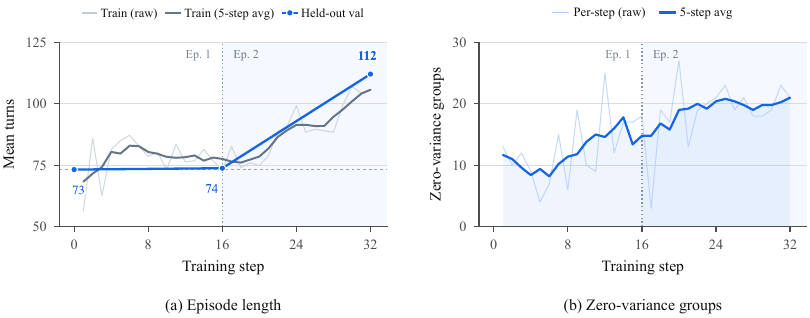}
  \caption{Additional training dynamics of \officemodel{} across 32 DPPO-TV steps.  (a)~Mean turns per episode on training rollouts (faint raw, heavy 5-step moving average) and held-out validation checkpoints (Table~\ref{tab:behaviour}a).  (b)~Zero-variance rollout groups evicted per step (faint raw, heavy 5-step moving average).}
  \label{fig:dynamics_app}
\end{figure}

Figure~\ref{fig:dynamics_app}a plots mean episode turns across training rollouts and held-out validation checkpoints (Table~\ref{tab:behaviour}a), mirroring the two-phase validation dynamics (\S\ref{sec:exp-behaviour}): steep Epoch~1 score gains (Figure~\ref{fig:dynamics}a) occur at flat turn length, whereas Epoch~2 brings slower gains with rising length.
Figure~\ref{fig:dynamics_app}b shows that zero-variance group evictions (\S\ref{sec:loss}) roughly double over training, from about 10 to 20 per step (averaging 12.7 per step in Epoch~1 and 18.8 in Epoch~2 alongside the rising scores in Figure~\ref{fig:dynamics}a).
Because single-goal tasks ($k=1$) produce binary outcomes ($S\in\{0,1\}$) whereas multi-goal tasks ($k>1$) provide graded partial credit, including multi-goal tasks helps preserve within-group score variance as training progresses (\S\ref{sec:dataset}).

\subsection{Paired Trajectory Case Studies: Emergent Verification vs.\ Tool-Layer Bottleneck}
\label{app:trajectory}

\begin{figure}[htbp]
  \centering
  \includegraphics[width=\textwidth]{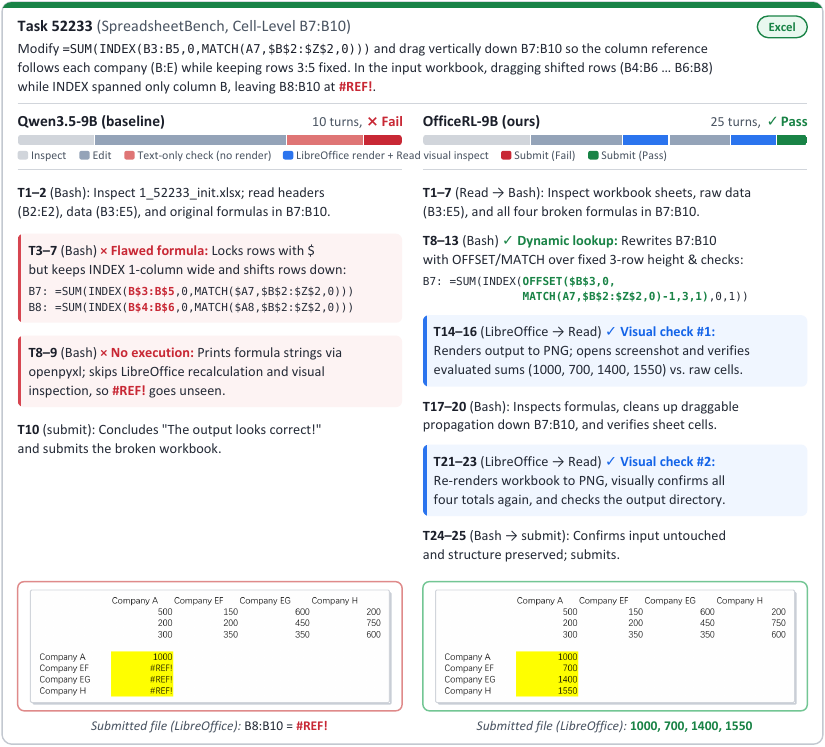}
  \caption{Paired success case on SpreadsheetBench task~\texttt{52233} (Qwen3.5-9B vs.\ \officemodel{}).  Top bars show proportional turn-phase breakdowns across 10 and 25 turns; shaded blocks highlight the divergence (the baseline's flawed formula and unexecuted text check in red vs.\ \officemodel{}'s two LibreOffice render--inspect passes in blue); bottom panels show actual LibreOffice renders of the submitted workbooks.}
  \label{fig:trajectory}
\end{figure}

\begin{figure}[htbp]
  \centering
  \includegraphics[width=\textwidth]{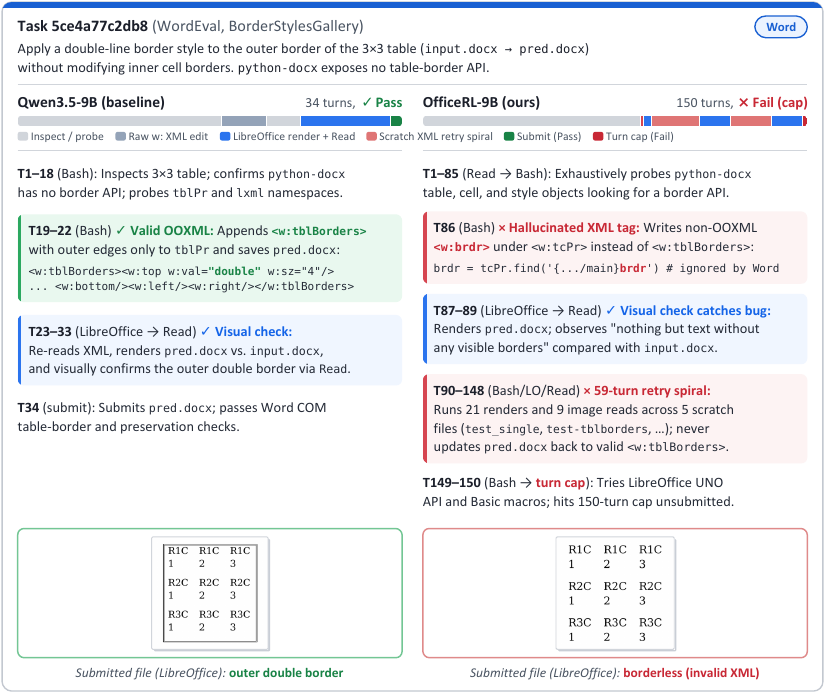}
  \caption{Paired failure/bottleneck case on WordEval task~\texttt{case-atomic-5ce4a77c2db8} (Qwen3.5-9B, 34 turns, Pass vs.\ \officemodel{}, 150 turns, Fail at turn cap).  \officemodel{}'s visual verification catches its invalid \texttt{<w:brdr>} XML immediately (blue), but lacking a native \texttt{python-docx} table-border API or turn-cap penalty it enters a 59-turn scratch retry loop (red) and times out leaving \texttt{pred.docx} borderless (bottom renders).}
  \label{fig:trajectory_word}
\end{figure}

Figures~\ref{fig:trajectory} and~\ref{fig:trajectory_word} contrast two paired external trajectories of Qwen3.5-9B and \officemodel{}, illustrating both sides of the behavioral analysis in \S\ref{sec:exp-behaviour}.

\paragraph{Success case: emergent edit--render--inspect on SpreadsheetBench.}
Figure~\ref{fig:trajectory} visualizes the SpreadsheetBench task~\texttt{52233} contrast summarized in \S\ref{sec:exp-behaviour}: both policies locate the data table (\texttt{B2:E5}) and broken formulas (\texttt{B7:B10}) within the first few turns before diverging over 10 vs.\ 25 turns on visual verification.

\paragraph{Failure case: Word tool-layer bottleneck and Epoch-2 retry loop on WordEval.}
Figure~\ref{fig:trajectory_word} shows the opposite outcome on WordEval task~\texttt{case-atomic-5ce4a77c2db8} (\texttt{BorderStylesGallery}), which asks for a double-line outer border on a $3\times 3$ table.
Because \texttt{python-docx} exposes no native table-border API, both models must write raw \texttt{w:} OOXML.
The baseline inserts valid \texttt{<w:tblBorders>} markup at turn~22, verifies the render once, and passes in 34 turns.
\officemodel{} spends 85 turns probing library attributes before writing a hallucinated \texttt{<w:brdr>} tag inside \texttt{<w:tcPr>} at turn~86.
Its learned \emph{edit--render--inspect} workflow catches the bug immediately at turns~87--89 (observing ``nothing but text without any visible borders''), confirming that visual self-checking fires reliably even on Word.
Without a border primitive or turn-cap discount, however, it spends 59 turns on scratch tests (21 renders, 9 image reads, and late macro attempts) and times out at 150 turns leaving \texttt{pred.docx} borderless.

\clearpage

\section{Policy Agent and Task-Generation Prompts}
\label{app:prompts}
\raggedbottom

\subsection{Policy Agent System Prompt}

All training rollouts, held-out validation runs, and external benchmark evaluations (\S\ref{sec:catalog}, \S\ref{sec:train-setup}, \S\ref{sec:eval-setup}, Appendix~\ref{app:external}) use the following system prompt verbatim.

\begin{promptbox}{Policy agent system prompt}
You are an Office document editing agent working in an isolated Linux workspace.

Your working directory is /workspace. Read, Write, and Edit take absolute paths, so a file named by a relative path such as \texttt{TASK.md} is \texttt{/workspace/TASK.md} to them.

DOCX, XLSX, and PPTX files are binary; do not open them with Read, Write, or Edit. Work through Bash, using the installed openpyxl, XlsxWriter, python-docx, python-pptx, lxml, Pillow, and pypdf libraries. Open the document with the library, change it, and save it with the library: that is what leaves every part you did not touch intact.

The file you save must still hold everything it held before, apart from the change you were asked to make. Do not rebuild the document from scratch, and do not modify the other uploaded files.

Before you finish, check your own work: reopen the saved file from disk with the library and read the property you were told to change back out of it. To see how a page renders, convert it to PDF with LibreOffice headless, rasterize it with pdftoppm -png, and Read the image.

Do not install packages or access the network.
\end{promptbox}

\subsection{Task-Generation System Prompts and Core Planning Rules}

Below we reproduce the core Generator and Auditor system prompts (omitting routine workspace-path and preview guardrails) together with the verbatim goal-design and value-disclosure instructions from the Generator \texttt{PLAN} turn (\S\ref{sec:synthesis}).
Generator turns (\texttt{PLAN}, \texttt{BUILD\_INITIAL}, \texttt{BUILD\_GOLD}, and repairs) share one conversation, while Auditor turns (\texttt{AUDIT\_INITIAL}, \texttt{AUDIT\_GOLD}) run in a separate conversation; full turn templates and JSON output schemas are provided in the released codebase.

\begin{promptbox}{Generator system prompt (core excerpt)}
You are the single Generator Agent responsible for one Office task from content planning through mutable initial-document construction, fixed-rule parameter binding, gold-document edits, and repairs. Preserve and use conversation history when a turn is resumed. Work only in the active workspace named in the current request, inspect existing artifacts before changing them, and choose the concrete implementation yourself. Never declare that a task passed validation or publish it; the Python orchestrator owns all acceptance decisions. Do not spawn subagents. \emph{[Workspace-path, preview, and JSON-schema guardrails omitted.]}
\end{promptbox}

\begin{promptbox}{Auditor system prompt (core excerpt)}
You are the single independent Auditor Agent for one Office task. Preserve and use your own review history, inspect every supplied artifact, task goal, selector, and binding, and report concrete visual, content, instruction, and GUI-feasibility findings. Use the tools and capabilities granted for the current turn, but keep the supplied Office artifact, context, renders, and references unchanged; write only review helpers and derived evidence. Never claim final pass/fail; the Python orchestrator derives decisions from concrete blocking problems. Do not spawn subagents. \emph{[Workspace-path, preview, and JSON-schema guardrails omitted.]}
\end{promptbox}

\begin{promptbox}{Core planning and value-disclosure rules (verbatim excerpt from Generator \texttt{PLAN} turn)}
\emph{[Preceded by the sampled PersonaHub persona, selected rule specifications and paired scorer sources, up to three style-reference PNGs, and the output schema:]}

Planning requirements:

- The planned initial document must be realistic, coherent, and useful before the requested edits.

- Every goal must be deterministic, compatible with any other goal, and false in the initial document.

- Assign each selected \texttt{rule\_name} exactly once through \texttt{scoring\_rule\_name}. Use only the selected rule specifications above. Read the paired scorer source to confirm parameters and to infer a tighter selector or extra invariant the implementation actually checks.

- Write one scored change per goal, preferably one \texttt{desired\_state} item: the target the parameters can select and the one value the rule can check. Do not add extras the rule cannot evaluate, such as keeping other text, order, connectors, layout, or style unchanged.

- \texttt{goal} must name the visible Office object that \texttt{desired\_state} applies to. If the object does not exist in the initial document, say to create it. Do not turn that creation step into an extra scored claim.

- The policy reads the instruction and never the parameters, so \texttt{goal} must determine every value its rule is scored against -- and a value is determined in one of two ways.

\quad A choice is a value nothing in the file records, and \texttt{goal} must state it. A colour or a magnitude is a choice, so write it out the way a user would: ``\#2F75B5'' or ``RGB(47, 117, 181)'', ``36 characters wide'', ``1.2 seconds'', ``1.5 lines''. A colour word alone does not pick one hex out of the many oranges and is rejected. Where the choice is a name for a concept rather than a number -- a label position, a numbering style, a 3-D preset -- name the concept in user language (``outside the end of each bar'', ``numbered 1., 2., 3.'') and never the format token itself.

\quad A result is a value the initial document already fixes: a total, a count, an average, a looked-up entry, a derived text or date, a range or a reference. \texttt{goal} asks for it the way the file's owner would -- which data, which records, what the result is for -- and settles every convention the data leaves open, such as whether an end date counts, how ties are broken or what an unmatched key gets. It must not state the result, because the policy producing it is the task; a goal that writes out a result it was meant to ask for has become data entry. Nor does it prescribe the method -- the steps, the key columns to match, the function to use -- when the data already settles them, since working that out is part of the task too.

\quad \texttt{desired\_state} records the result either way, since only the goal reaches the policy.

- Keep all goals inside the single planned Office file.

- Except for \texttt{scoring\_rule\_name}, do not expose evaluator, rule specification, scorer, OOXML, internal identifier, or reference-image implementation details in plan fields or visible Office content.
\end{promptbox}

\section{Licensing and Data Provenance}
\label{app:licensing}

All assets are released at \url{https://github.com/baidu-frontier-research/OfficeRL}.
The codebase, \officerules{}, synthesis pipelines, and Docker sandbox are under Apache~2.0; \officedataset{} and the 96-task validation set are under CC~BY~4.0; and \officemodel{} weights are under the base Qwen3.5-9B license \citep{qwen2026qwen35} (external benchmarks are not redistributed).
Both released task sets are fully synthetic (\S\ref{sec:synthesis}) with no third-party user documents, crawled templates, or Common Crawl files redistributed.
Full licensing and takedown details are provided in the repository.

\end{document}